%% file: main.tex
\PassOptionsToPackage{table,dvipsnames}{xcolor}
\PassOptionsToPackage{framemethod=tikz}{mdframed}
\PassOptionsToPackage{authoryear,round}{natbib}
\documentclass[11pt,a4paper,onecolumn,logo]{hunyuan_arxiv}

\input{templates/preamble}

\input{templates/metadata}

\begin{document}
\maketitle
\paperauthornotes
\begin{abstract}

\input{sections/abstract}
\end{abstract}

\input{sections/body}

\input{sections/references_placeholder}

\clearpage
\appendix
\counterwithin{table}{section}
\counterwithin{figure}{section}
\input{sections/appendix_outline}

\end{document}

%% file: templates/preamble.tex
\usepackage{natbib}
\usepackage{microtype}
\usepackage{multirow}
\usepackage{wrapfig}
\usepackage{subcaption}
\usepackage{nicefrac}
\usepackage{bbm}
\usepackage{tikz}
\usetikzlibrary{arrows.meta,positioning,fit,backgrounds}
\usepackage[most]{tcolorbox}
\newtheorem{proposition}{Proposition}

\usepackage{paper-outline}

\renewcommand{\abscontent}{}
\renewenvironment{abstract}
  {\begin{tcolorbox}[
      colback=gblue9!5,colframe=gblue9!5,boxrule=0pt,arc=6pt,
      left=8pt,right=8pt,top=6pt,bottom=6pt,breakable]
   \absfont}
  {\end{tcolorbox}\par\bigskip}

\AtBeginDocument{%
  \setlength{\parindent}{0pt}%
  \setlength{\parskip}{0.6\baselineskip plus 2pt}%
  \setlength{\emergencystretch}{1em}%
}

\newcommand{\SFTBandTableWidth}{0.40\columnwidth}

\AtBeginEnvironment{wraptable}{%
  \captionsetup{font=small,justification=raggedright,singlelinecheck=false}%
}

\makeatletter
\def\AB@authnote#1{}
\def\AB@affilnote#1{}
\renewcommand\AB@affilsepx{\protect\\[2pt]\protect\Affilfont}
\makeatother

\renewcommand\Affilfont{\normalfont\fontsize{9}{12}\selectfont}

%% file: templates/metadata.tex
\title{Successful Trajectories Are Not Enough: Understanding Model-Dependent RL in Compositional Reasoning}
\renewcommand{\today}{2026-12-7}

\author{%
  Han Song\textsuperscript{1,2,*}\quad
  Zhilin Wang\textsuperscript{5,*}\quad
  Xinshuai Guo\textsuperscript{3}\quad
  Zhiting Zhou\textsuperscript{3}\quad
  Zhiyang Liang\textsuperscript{2,6}\\
  Yafu Li\textsuperscript{1}\quad
  Shunkai Zhang\textsuperscript{4}\quad
  Dolly Deng\textsuperscript{2}\quad
  Rongyuan Lin\textsuperscript{2}\quad
  Bo Li\textsuperscript{7}\\
  Junjie Wu\textsuperscript{2,\textdagger}\quad
  Suncong Zheng\textsuperscript{2,\textdagger}\quad
  Songtao Lu\textsuperscript{1,\textdagger}\quad
  Yu Cheng\textsuperscript{8,\textdagger}%
}

\affil{\textsuperscript{1}The Chinese University of Hong Kong\quad
       \textsuperscript{2}Hunyuan Team, Tencent}
\affil{\textsuperscript{3}Tsinghua University\quad
       \textsuperscript{4}Peking University}
\affil{\textsuperscript{5}Shanghai Artificial Intelligence Laboratory\quad
       \textsuperscript{6}Fudan University}
\affil{\textsuperscript{7}University of Illinois Urbana-Champaign\quad
       \textsuperscript{8}Nanyang Technological University}

\newcommand{\paperauthornotes}{%
  \footnotetext[1]{Equal contribution}%
  \footnotetext[2]{\raggedright Corresponding authors:
    \mbox{Junjie Wu (\texttt{jackjunjwu@tencent.com})};
    \mbox{Suncong Zheng (\texttt{congzheng@tencent.com})};
    \mbox{Songtao Lu};
    \mbox{Yu Cheng}.}%
}

%% file: sections/abstract.tex
Reinforcement learning with verifiable rewards (RLVR) has substantially advanced language model reasoning, yet identifying base models with greater RL potential remains challenging. 
Our controlled experiments on AlgeScope, an abstract-algebra benchmark with controllable compositional complexity, reveal that conventional pre-RL indicators do not consistently predict models' RL responsiveness.
Despite lower initial performance and solution coverage, Mistral-Small-24B gains 28.57 percentage points through RL, outperforming Qwen2.5-32B and Qwen3-30B-A3B, which gain only 3.40 and 2.13 points. We find that the availability of successful trajectories does not guarantee their stable consolidation through RL and identify coordination quality as an important yet overlooked factor. Weaker RL responders often lack clearly defined structural dependencies between subproblems, and such coordination ambiguity can hinder the reinforcement of successful trajectories. 
We use structural supervision to enforce a more explicit and consistent reasoning structure in the Qwen models, improving pre-RL OOD performance and reducing structural errors. Nevertheless, these improvements do not translate into substantial subsequent RL gains. Similar limitations in Qwen2.5-Instruct further suggest that coordination-related RL learnability may be difficult to improve through post-training alone.
Our code is available at \url{https://github.com/minebetter/AlgeScope}.

%% file: sections/body.tex
\input{sections/introduction}

\input{sections/related_work}
\input{sections/experimental_setup}

\input{sections/rl_generalization}
\input{sections/compositional_execution}

\input{sections/compositional_interventions}

\input{sections/discussion}

%% file: sections/introduction.tex
\section{Introduction}
\label{sec:introduction}

Reinforcement learning with verifiable rewards(RLVR) has become an effective approach for improving the reasoning capabilities of large language models(LLMs), achieving substantial advances in mathematical and coding tasks\citep{dsr1}. Previous studies show that different models and training initializations vary in their responsiveness to RL\citep{zeng2025simplerl,dong2026rlstarts}, making it a critical problem to select a suitable baseline model that can achieve greater improvements through RL training.

Researchers typically favor models with higher initial performance as strong initial competence may provide a better foundation for subsequent RL. Higher Pass@large k is also often considered an indicator of larger RL potential gains, since it reflects broader coverage of successful reasoning behaviors that RL can reinforce\citep{yue2025reasoningcapacity}. Some studies further suggest that generalization loss on held-out data\citep{kang2026quagmires}, which measures how well a model generalizes beyond its supervised training examples, can better predict post-RL performance. Researchers also consider the availability of effective training signals when selecting baseline models for RL, because only groups containing both correct and incorrect trajectories can provide nonzero group-relative advantages.

However, our controlled RL experiments across six approximately 30B-scale models on AlgeScope, an abstract-algebra benchmark with controllable compositional complexity, reveal that conventional pre-RL indicators do not consistently predict subsequent RL gains. Despite lower initial performance, pass@32, and OOD accuracy, Mistral-Small-24B achieves greater RL gains and higher post-RL accuracy than Qwen2.5-32B and Qwen3-30B-A3B (40.33\% vs. 34.82\% and 34.43\%) under the same RL training protocol.
We reveal that the presence of successful trajectories does not guarantee their consolidation into consistently successful reasoning. 
On a fixed subset of training problems, fewer than 10\% of Qwen2.5's and Qwen3's initially low-success questions (1–2/8) reach 6/8 successes after RL, compared with 73.7\% for Mistral-Small-24B.

We identify coordination quality as an important but overlooked factor in RL training and find substantial differences in how models organize their compositional reasoning. Stronger RL responders tend to first establish a global understanding of the problem and maintain explicit coordination structures.
In contrast, weaker RL responders, such as Qwen2.5 and Qwen3, are more likely to proceed directly to local computations without clearly establishing transitions and dependencies between subproblems. We characterize this lack of clearly distinguishable structural relationships as coordination ambiguity and demonstrate how it can induce interfering policy updates that hinder the reinforcement of successful reasoning trajectories.
Comparisons of first-error patterns before and after RL suggest that Qwen models struggle to develop more reliable coordination behaviors through RL training, with structural errors remaining a persistent bottleneck.

To examine whether improving explicit coordination through supervision can enhance subsequent RL learnability, we finetune Qwen2.5 and Qwen3 using ordinary and structurally enhanced CoT trajectories generated by GPT-5.6-sol.
The result reveals that ordinary CoT supervision yields limited improvements on AlgeScope, whereas structurally enhanced CoT increases OOD accuracy greatly (20.06\% for Qwen2.5 and 13.69\% for Qwen3). 
But these substantial pre-RL improvements do not translate into significant additional gains during subsequent RL training. 
We also observe that Qwen2.5-32B-Instruct, the officially post-trained variant of its base model, exhibits similarly limited RL improvements. 
Therefore, coordination-related RL learnability may depend more strongly on capabilities inherited from pretraining and cannot be enhanced through simple post-training interventions. Our main contributions are summarized as follows:

\begin{itemize}
\item \textbf{Model-dependent RL gains beyond conventional pre-RL indicators.}
We introduce AlgeScope, a specialized abstract-algebra benchmark, and demonstrate through controlled experiments that conventional pre-RL indicators may not consistently predict subsequent RL improvements. We reveal that successful trajectory availability does not guarantee effective consolidation through RL.

\item \textbf{Coordination ambiguity as a potential barrier to RL reinforcement.}
We identify distinct coordination patterns across models, with weaker RL responders exhibiting less explicit representations of subproblem dependencies. We further provide theoretical and empirical evidence that coordination ambiguity can hinder the reinforcement of successful reasoning trajectories.

\item \textbf{Structural supervision improves compositional reasoning but does not resolve limited RL responsiveness.}
We demonstrate that structurally enhanced CoT supervision can improve compositional generalization in Qwen2.5 and Qwen3 base models, yet yields only modest additional gains during subsequent RL. Qwen2.5-Instruct also exhibits limited RL improvements, suggesting that simple post-training interventions are not sufficient to overcome coordination limitations and improve RL responsiveness.
\end{itemize}

%% file: sections/related_work.tex
\section{Related Work}
\label{sec:relatedwork}

\subsection{Model-dependent RL Learnability}

Reinforcement learning with verifiable rewards (RLVR) has renewed debate over whether post-training expands reasoning capabilities or primarily increases the probability of already accessible solutions. Studies based on large-sample pass@$k$ and process-aware evaluation have reached different conclusions about how RL changes the reasoning capability boundary \citep{yue2025reasoningcapacity,wen2026implicit}. Beyond this debate, \citet{zeng2025simplerl} document distinct RL training dynamics across open base-model families, while \citet{kang2026quagmires} show that higher supervised fine-tuning (SFT) scores need not translate into better post-RL performance. More recently, \citet{dong2026rlstarts} demonstrate that on-policy distillation can improve subsequent RL outcomes even with little immediate accuracy gain, and that pre-RL pass@$k$ alone does not explain this advantage.

\subsection{Compositional Generalization and Verifiable Reasoning Processes}

Controlled reasoning environments make it possible to separate the mastery of elementary operations from their composition over longer dependency chains. \citet{zhang2026interplay} use synthetic reasoning tasks to isolate the effects of pre-training, mid-training, and RL on extrapolative and contextual generalization. \citet{wang2026sharper} study how sharpening atomic-step probabilities can improve multi-step reasoning, while \citet{kong2026modules} formalize compositional generalization in terms of reusable local skills and information-routing mechanisms. Complementarily, \citet{barzilai2026compositional} show theoretically that learnability from outcome rewards depends jointly on task structure and the initial model. Process-level benchmarks such as \citet{zheng2025processbench} further motivate locating the earliest erroneous reasoning step rather than relying only on final answers. 

\subsection{Reasoning Organization and Post-training Dynamics}

Recent studies have begun to characterize how post-training reshapes reasoning trajectories. \citet{chen2026reshaping} analyze RL as the selection of reasoning patterns through changes at a sparse set of critical tokens, whereas \citet{venhoff2026basemodels} distinguish pre-existing reasoning mechanisms from learned heuristics for invoking them. \citet{matsutani2026rlsqueezes} contrast the effects of SFT and RL on reasoning-path distributions and step-level graphs. Other work studies intermediate-granularity credit assignment \citep{guo2025segment}, explicitly learned problem-solving abstractions \citep{qu2026rlad}, and the compatibility or informativeness of supervised reasoning trajectories \citep{huang2026tessy,yang2026informative}.

%% file: sections/experimental_setup.tex
\section{AlgeScope: Task Construction and Evaluation Protocols}
\label{sec:setup}

This section introduces AlgeScope, a controlled framework for
investigating compositional reasoning behaviors of models under RL.

\subsection{Controlled Algebraic Task Construction}
\label{sec:setup:algebra}

AlgeScope constructs compositional reasoning tasks from 30  algebraic rule templates.
Each template defines a carrier set equipped with a
template-specific binary operation (denoted generically
by $\circ$), a unary inversion operation $\operatorname{inv}$,
and an identity element $e$.
For example, a bank transaction system
represents deposits and withdrawals as $\mathrm{D}_n$ and
$\mathrm{W}_n$, with $\mathrm{D}_3 \circ \mathrm{W}_{10} = \mathrm{W}_7$, 
$\operatorname{inv}(\mathrm{D}_n) = \mathrm{W}_n$ and $ e \circ \mathrm{W}_n = \mathrm{W}_n$. Based on these rules, automatic generators and verifiers of AlgeScope construct three types of problems: expression evaluation, single equation solving, and systems of equations. 

We define problem difficulty by the number of operand occurrences. The RL training set comprises 90,000 problems with difficulties ranging from 2 to 5, while the validation set contains 3,000 distinct problems spanning difficulties 2 to 17. We classify validation problems within the training difficulty range as in distribution (ID) and the remaining problems as out of distribution (OOD).

\input{figures/algescope_overview}

\subsection{Atomic Execution and Compositional Coordination}
\label{sec:setup:execution}

Solving such compositional reasoning problems requires two complementary
capabilities: \textbf{atomic execution} and
\textbf{compositional coordination}. Atomic execution refers to the ability to correctly perform local computations according to the given rules, while compositional coordination involves \emph{operation scheduling},
\emph{symbolic transformation}, and \emph{state management}.

We define the earliest adopted error in a reasoning trajectory as the \emph{first error}, which helps identify the primary bottleneck in solving long-horizon compositional problems. We classify a first error as a local computation error (M1) if it occurs during the execution of an individual operation, or as a structural error (M2) if it involves incorrect subproblem selection, dependency coordination, or intermediate-state updates.

\subsection{Models and Training Settings}
\label{sec:setup:training}

We primarily evaluate six pretrained models of comparable scale:
Qwen2.5-32B, Qwen3-30B-A3B,
Mistral-Small-24B, Gemma-3-27B, GLM-4-32B,
and OLMo-3-32B. These models span diverse architectures
and pretraining families. Each model undergoes 64 updates
of rejection sampling fine-tuning (RFT) to unify the
output format, followed by 200 RL steps with verifiable
outcome rewards. For RL training, we adopt Group Relative Policy
Optimization (GRPO) with group mean centered advantages.
For each training question $x$, we sample $G$ responses
$\{y_i\}_{i=1}^{G}$ and assign a binary reward
based on answer correctness:
\begin{equation}
r_i = \mathbb{I}[\operatorname{Verify}(x,y_i)=1],
\qquad
A_i = r_i - \frac{1}{G}\sum_{j=1}^{G}r_j.
\label{eq:grpo-advantage}
\end{equation}

The token level clipped objective for a single
rollout group is expressed as
\begin{equation}
\mathcal{L}_{\mathrm{GRPO}}^{(x)}(\theta)
=
-\frac{1}{\sum_{i=1}^{G}T_i}
\sum_{i=1}^{G}\sum_{t=1}^{T_i}
\min\left(
\rho_{i,t}(\theta)A_i,\,
\operatorname{clip}\left(
\rho_{i,t}(\theta),1-\epsilon,1+\epsilon
\right)A_i
\right),
\label{eq:grpo-objective}
\end{equation}
where $T_i$ is the response length and
$\rho_{i,t}(\theta)$ denotes the token probability
ratio between the current and rollout policies.
Detailed experimental settings are provided in
Appendix~\ref{app:protocol}.

%% file: figures/algescope_overview.tex
\begin{figure}[!htbp]
\centering

\includegraphics[
    width=0.95\textwidth
]{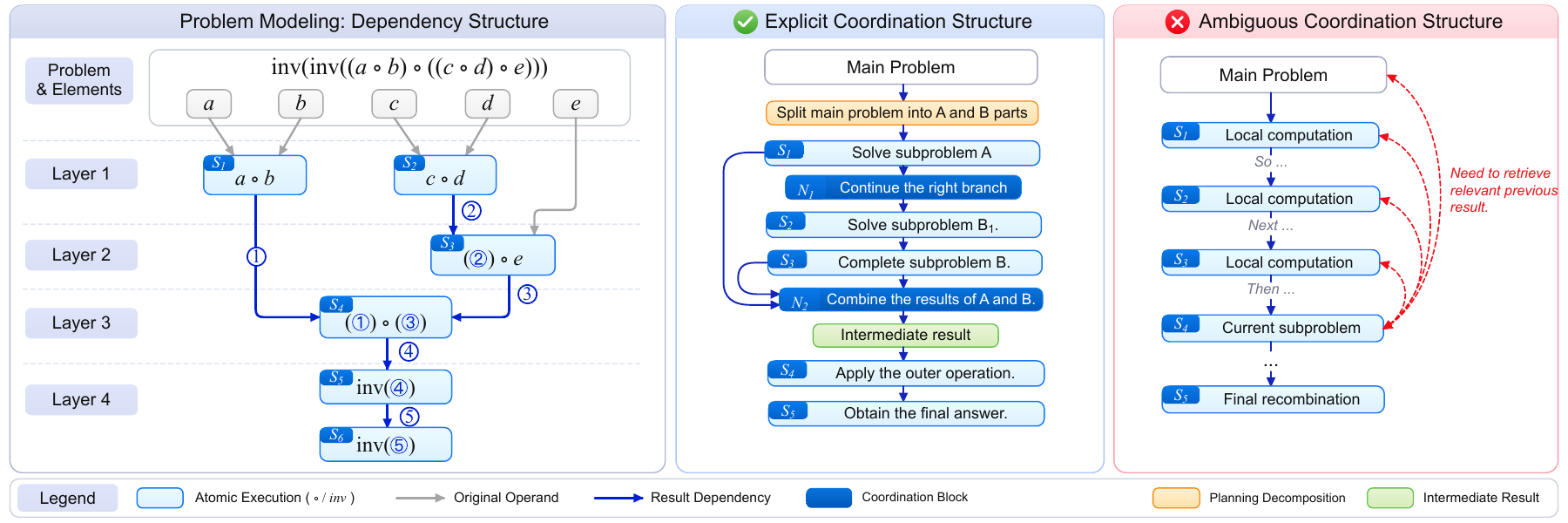}

\caption{
Coordination in compositional reasoning. Left:  An AlgeScope example illustrating the underlying dependency structure. Middle: Explicit coordination supports decomposition, intermediate-result tracking, and recombination. Right: Ambiguous coordination leaves these relationships implicit, requiring retrieval of relevant earlier results.
}

\label{fig:framework-overview}
\end{figure}

%% file: sections/rl_generalization.tex
\section{Model-dependent RL Performance}
\label{sec:generalization}

We investigate model-dependent RL gains and compositional
generalization across six pretrained models on AlgeScope.

\subsection{Heterogeneous RL Gains and Generalization}
\label{sec:generalization:matrix}

Substantial differences are observed in RL gains and generalization
across the six approximately 30B-scale models.
As shown in Table~\ref{tab:core-results}, Mistral-Small-24B achieves the largest overall gain of 28.57 percentage points (pp), far exceeding those of Qwen2.5-32B (3.40 pp) and Qwen3-30B-A3B (2.13 pp). It demonstrates strong RL responsiveness on compositional algebraic reasoning tasks. Gemma-3-27B gains 21.46 pp on the ID validation set, but improves by only 10.87 pp on OOD problems, indicating more limited generalization to longer compositions. Despite its relatively strong pre-RL performance, GLM-4-32B achieves the third-smallest RL gain among the six models, outperforming only the two Qwen models. The Qwen models present a particularly counterintuitive finding: despite their strong performance on other reasoning tasks, they achieve near zero improvements on AlgeScope.

These model-dependent differences extend beyond AlgeScope.
We also observe limited improvements for the Qwen models on SynLogic~\citep{synlogic}, a synthetic dataset and benchmark of verifiable logical reasoning tasks. Additional experiments across different model scales, problem formats, and training settings reveal similar model-dependent patterns. These results are provided in Appendix~\ref{app:extended}.

\input{tables/core_models_results}

\subsection{Conventional Pre-RL Indicators Are Insufficient}
\label{sec:generalization:sampling}

A common view is that RLVR primarily reinforces successful
reasoning trajectories already accessible to the initial
model, suggesting that pre-RL capabilities can help predict
subsequent RL improvements\citep{yue2025reasoningcapacity}. From this perspective, stronger
initial task performance, broader solution coverage, better
general reasoning and OOD performance, and more informative
training signals are often considered indicators of greater
RL potential. However, our experiments reveal that these
conventional pre-RL indicators do not consistently explain
the substantial differences in RL gains across models.

\paragraph{Initial task performance.}
Although Qwen2.5 and Qwen3 achieve the highest pre-RL ID and OOD accuracies among the six models, they exhibit the smallest RL gains. In contrast, Mistral starts with a much lower overall accuracy of 11.77\% but gains 28.57 percentage points (pp), ultimately outperforming both Qwen models. Moreover, Mistral and Gemma3 have nearly identical pre-RL accuracies (11.77\% vs. 11.73\%), yet their RL gains differ substantially (+28.57 vs. +13.57 pp).

\paragraph{Sampled solution availability.}
As shown in Table~\ref{tab:sampling}, initial solution coverage also fails to explain the differences in RL gains across models. Despite pre-RL pass@32 scores above 70\%, the Qwen models achieve only marginal RL gains, with their overall accuracies remaining around 34\% after training. In contrast, Mistral starts with a much lower pass@32 score of 46.90\% but reaches 40.33\% overall accuracy after RL, with a substantial average@8 gain of 26.31 percentage points.

\paragraph{General reasoning and logic performance.}
We also evaluate these models on general reasoning and logic benchmarks to examine whether general benchmark scores can predict their RL potential on compositional reasoning tasks. However, these scores also fail to consistently predict subsequent RL performance. For example, GLM4 outperforms Mistral on general logic benchmarks (49.63\% vs.\ 43.08\%), yet achieves substantially lower post-RL accuracy on AlgeScope (25.73\% vs.\ 40.33\%).

\input{tables/sampling_performance}

\paragraph{Generalization loss on held-out data.}
\citet{kang2026quagmires} suggest that generalization loss on held-out data after SFT may be a more reliable predictor of post-RL performance. However, our structural supervision experiments in Section~\ref{sec:interventions} show that Qwen2.5-32B achieves substantial improvements in OOD accuracy after structured SFT but exhibits only limited additional gains during subsequent RL.

\paragraph{Training signal availability.}
We further examine whether differences in RL gains can be explained by the availability of nonzero group-relative advantages. As shown in Table~\ref{tab:sampling}, Qwen2.5 and Qwen3 exhibit the highest proportions of mixed-reward groups (62.08\% and 63.33\%), exceeding Mistral (52.92\%) despite achieving substantially smaller RL gains.

\input{figures/rollout_analysis}

\subsection{Discovery and Consolidation of Successful Reasoning}
\label{sec:execution:rollout}

We sample eight responses per question at RL steps
$t\in\{0,100,200\}$ on a fixed pool of 480 training
questions shared across six models.
Let $K_t(q)\in\{0,\ldots,8\}$ denote the number of
successful responses for question $q$ at checkpoint $t$.
For each model, we define two initial cohorts:
zero-pass questions
$Q_{\mathrm{zeropass}}=\{q:K_0(q)=0\}$
and low-pass questions
$Q_{\mathrm{lowpass}}=\{q:K_0(q)\in\{1,2\}\}$.
Both cohorts remain fixed across subsequent checkpoints.
We track their success distributions to characterize
two complementary learning dynamics: the emergence
of successful trajectories on $Q_{\mathrm{zeropass}}$ and the consolidation of existing successes on
$Q_{\mathrm{lowpass}}$.

\paragraph{Zero-to-Positive.}
Figure~\ref{fig:rollout-distribution}(a) illustrates how RL changes the success distribution of each model's initially zero-pass questions $Q_{\mathrm{zeropass}}$. The size of this cohort, $|Q_{\mathrm{zeropass}}|$, broadly reflects initial performance, with models achieving lower pre-RL scores generally having more zero-pass questions. We define the \emph{zero-to-positive rate} as the proportion of these questions that yield at least one successful trajectory after RL training. This metric captures the emergence of successful trajectories and reflects models' ability to acquire and apply reusable reasoning behaviors across training problems. Zero-to-positive rates vary substantially across models. By step 200, only 28.3\% of Qwen2.5's and 32.2\% of Qwen3's initially zero-pass questions yield successful trajectories. In contrast, Mistral, Gemma3, and OLMo3 achieve rates close to 50\%, indicating greater progress in discovering successful trajectories during RL.

\paragraph{Low-to-Stable.}
RL is believed to reinforce existing successful trajectories and narrow exploration toward more consistent success. We find that the six models exhibit strikingly different capabilities to consolidate successful trajectories. As shown in Figure~\ref{fig:rollout-distribution}(b), only 31.8\% of Qwen3's and 38.5\% of Qwen2.5's initially low-pass questions achieve at least 3/8 successes after RL, compared with 63.3\% for OLMo3 and 73\% for Gemma3. Moreover, Mistral brings 63.6\% of their initially low-pass questions to at least 7/8 successes by step 200, suggesting more stable reinforcement of successful reasoning behaviors. In contrast to these consistent improvements, the two Qwen models exhibit fluctuating reinforcement progress. A large proportion of their initially low-pass questions regress to zero-pass status after RL training. By step 200, 22.4\% of Qwen3's and 10.8\% of Qwen2.5's initially low-pass questions have regressed to zero-pass status.

Through the analysis of Zero-to-Positive and Low-to-Stable reinforcement dynamics across six approximately 30B-scale models, we find that successful trajectories do not guarantee the stable consolidation of effective reasoning behaviors and that models differ markedly in their ability to reuse learned skills to discover new successful trajectories. These findings motivate us to further examine trajectory characteristics that may influence the reinforcement of successful reasoning behaviors.

%% file: tables/core_models_results.tex
\begin{table}[!htbp]
\centering
\caption{
Model-dependent RL generalization on AlgeScope.
Deductive accuracy (\%) before and after 200 RL updates,
with corresponding gains in percentage points (pp).
}
\label{tab:core-results}

\begingroup
\footnotesize
\setlength{\tabcolsep}{4pt}
\renewcommand{\arraystretch}{1.12}

\begin{tabular*}{0.92\textwidth}{
@{}l@{\extracolsep{\fill}}l!{\extracolsep{0pt}}rrr@{\extracolsep{\fill}}rrr@{}
}
\toprule
& &
\multicolumn{3}{c}{Accuracy (\%)} &
\multicolumn{3}{c}{RL Gain (pp)} \\
\cmidrule(lr){3-5}
\cmidrule(r){6-8}
Model & Stage &
Difficulty ID &
Difficulty OOD &
Overall &
$\Delta_{\mathrm{ID}}$ &
$\Delta_{\mathrm{OOD}}$ &
$\Delta_{\mathrm{Overall}}$ \\
\midrule

Mistral-Small-24B
& Pre-RL & 30.89 & 5.23 & 11.77 & & & \\
& \cellcolor{gray!15}RL200 & \cellcolor{gray!15}64.92 & \cellcolor{gray!15}31.93 & \cellcolor{gray!15}40.33 &
\textbf{+34.03} & \textbf{+26.70} & \textbf{+28.57} \\
\addlinespace[4pt]

Gemma-3-27B
& Pre-RL & 29.06 & 5.81 & 11.73 & & & \\
& \cellcolor{gray!15}RL200 & \cellcolor{gray!15}50.52 & \cellcolor{gray!15}16.68 & \cellcolor{gray!15}25.30 &
\underline{+21.46} & \underline{+10.87} & \underline{+13.57} \\
\addlinespace[4pt]

OLMo-3-32B
& Pre-RL & 27.36 & 7.47 & 12.53 & & & \\
& \cellcolor{gray!15}RL200 & \cellcolor{gray!15}47.25 & \cellcolor{gray!15}14.62 & \cellcolor{gray!15}22.93 &
+19.89 & +7.15 & +10.40 \\
\addlinespace[4pt]

GLM-4-32B
& Pre-RL & 40.05 & 8.50 & 16.53 & & & \\
& \cellcolor{gray!15}RL200 & \cellcolor{gray!15}54.71 & \cellcolor{gray!15}15.83 & \cellcolor{gray!15}25.73 &
+14.66 & +7.33 & +9.20 \\
\addlinespace[4pt]

Qwen2.5-32B
& Pre-RL & 59.59 & 21.49 & 31.42 & & & \\
& \cellcolor{gray!15}RL200 & \cellcolor{gray!15}66.94 & \cellcolor{gray!15}23.50 & \cellcolor{gray!15}34.82 &
+7.35 & +2.01 & +3.40 \\
\addlinespace[4pt]

Qwen3-30B-A3B
& Pre-RL & 62.04 & 21.82 & 32.30 & & & \\
& \cellcolor{gray!15}RL200 & \cellcolor{gray!15}65.31 & \cellcolor{gray!15}23.55 & \cellcolor{gray!15}34.43 &
+3.27 & +1.73 & +2.13 \\

\bottomrule
\end{tabular*}
\endgroup
\end{table}

%% file: tables/sampling_performance.tex
\begin{table}[!htbp]
\centering
\caption{
Static reasoning performance, pre-RL training signal
availability, and sampled solution availability (\%).
General benchmark scores are measured on raw base models.
Mixed Groups denotes the proportion of mixed-reward
groups among 480 shared training questions.
Average@8 and Pass@32 are evaluated on pre-RL
and post-RL checkpoints.
}
\label{tab:sampling}

\begingroup
\scriptsize
\setlength{\tabcolsep}{3pt}
\renewcommand{\arraystretch}{1.20}

\begin{tabular*}{\textwidth}{
@{\extracolsep{\fill}}lcccrrrrrr@{}
}
\toprule

&
\multicolumn{2}{c}{General Benchmarks (\%)} &
\multicolumn{1}{c}{Training Signal} &
\multicolumn{3}{c}{Average@8 (\%)} &
\multicolumn{3}{c}{Pass@32 (\%)} \\

\cmidrule(lr){2-3}
\cmidrule(lr){4-4}
\cmidrule(lr){5-7}
\cmidrule(l){8-10}

Model
& \shortstack{Reasoning\\Avg.}
& \shortstack{Logic\\Avg.}
& Mixed (\%)
& Pre-RL & RL200 & $\Delta$ (pp)
& Pre-RL & RL200 & $\Delta$ (pp) \\

\midrule

Mistral-Small-24B
& 55.74 & 43.08
& 52.92
& 12.37 & 38.68 & \textbf{+26.31}
& 46.90 & 69.50 & \textbf{+22.60} \\

Gemma-3-27B
& 50.62 & 41.91
& 49.79
& 10.77 & 25.16 & \underline{+14.39}
& 47.13 & 61.23 & \underline{+14.10} \\

OLMo-3-32B
& 43.69 & 45.47
& 60.83
& 11.59 & 22.56 & +10.97
& 53.13 & 61.47 & +8.34 \\

GLM-4-32B
& 55.66 & \textbf{49.63}
& 58.33
& 15.05 & 24.23 & +9.18
& 52.83 & 63.00 & +10.17 \\

Qwen2.5-32B
& \textbf{57.99} & \underline{47.85}
& 62.08
& \underline{27.81} & 31.80 & +3.99
& \underline{70.67} & 74.17 & +3.50 \\

Qwen3-30B-A3B
& \underline{57.35} & 45.44
& 63.33
& \textbf{28.93} & 32.05 & +3.12
& \textbf{71.53} & 73.53 & +2.00 \\

\bottomrule
\end{tabular*}
\endgroup
\end{table}

%% file: figures/rollout_analysis.tex
\begin{figure}[!htbp]
\centering

\begin{minipage}[t]{0.63\textwidth}
    \vspace{0pt}

    \begin{subfigure}[t]{\linewidth}
        \centering
        \includegraphics[
            width=\linewidth
        ]{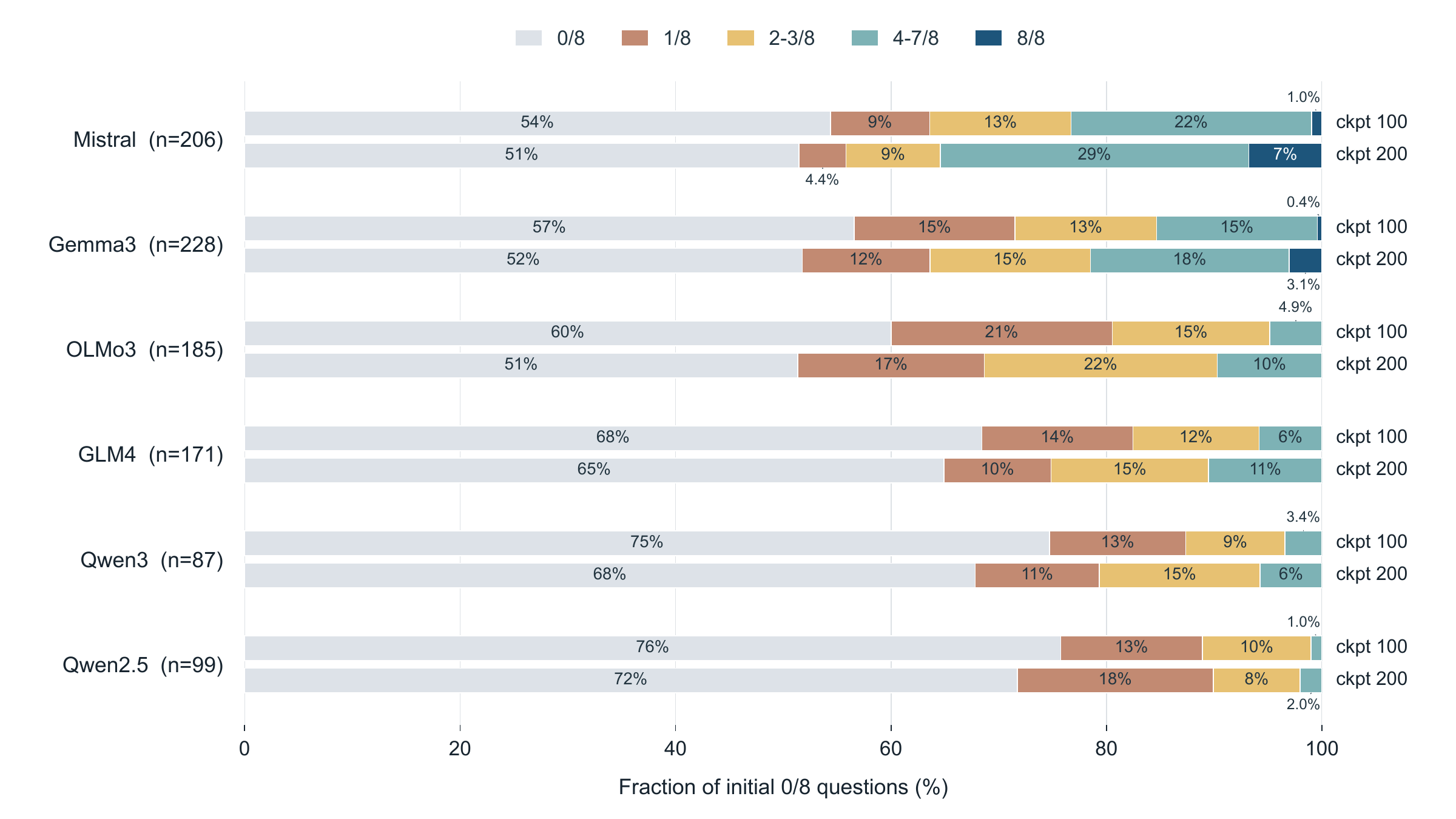}
        \phantomsubcaption
        \label{fig:initial-zero}
    \end{subfigure}

    \par\vspace{0.05cm}

    \begin{subfigure}[t]{\linewidth}
        \centering
        \includegraphics[
            width=\linewidth
        ]{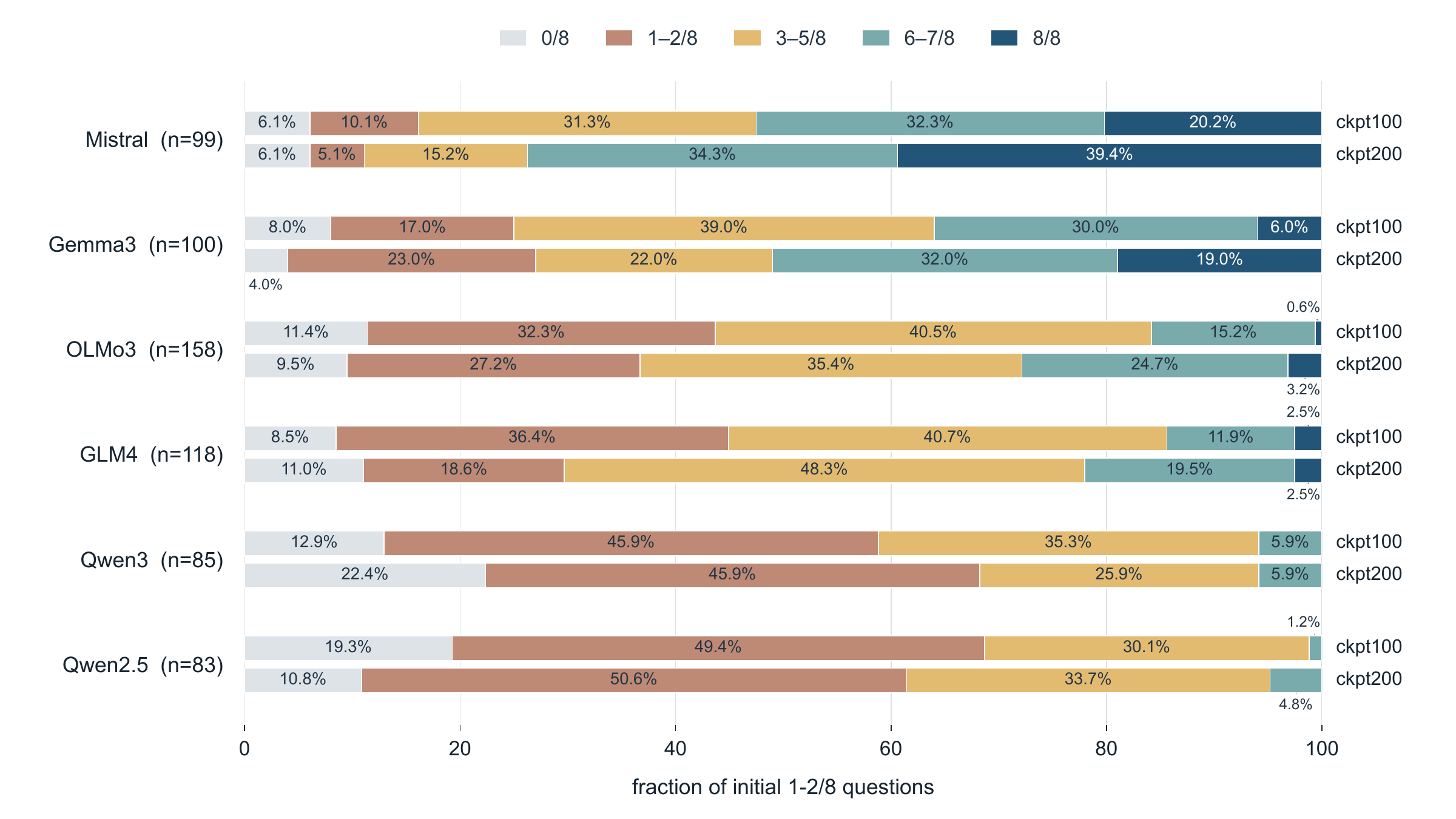}
        \phantomsubcaption
        \label{fig:low-pass}
    \end{subfigure}
\end{minipage}%
\hfill
\begin{subfigure}[t]{0.35\textwidth}
    \vspace{0pt}
    \centering
    \vspace*{0.3cm}
    \includegraphics[
        width=\linewidth
    ]{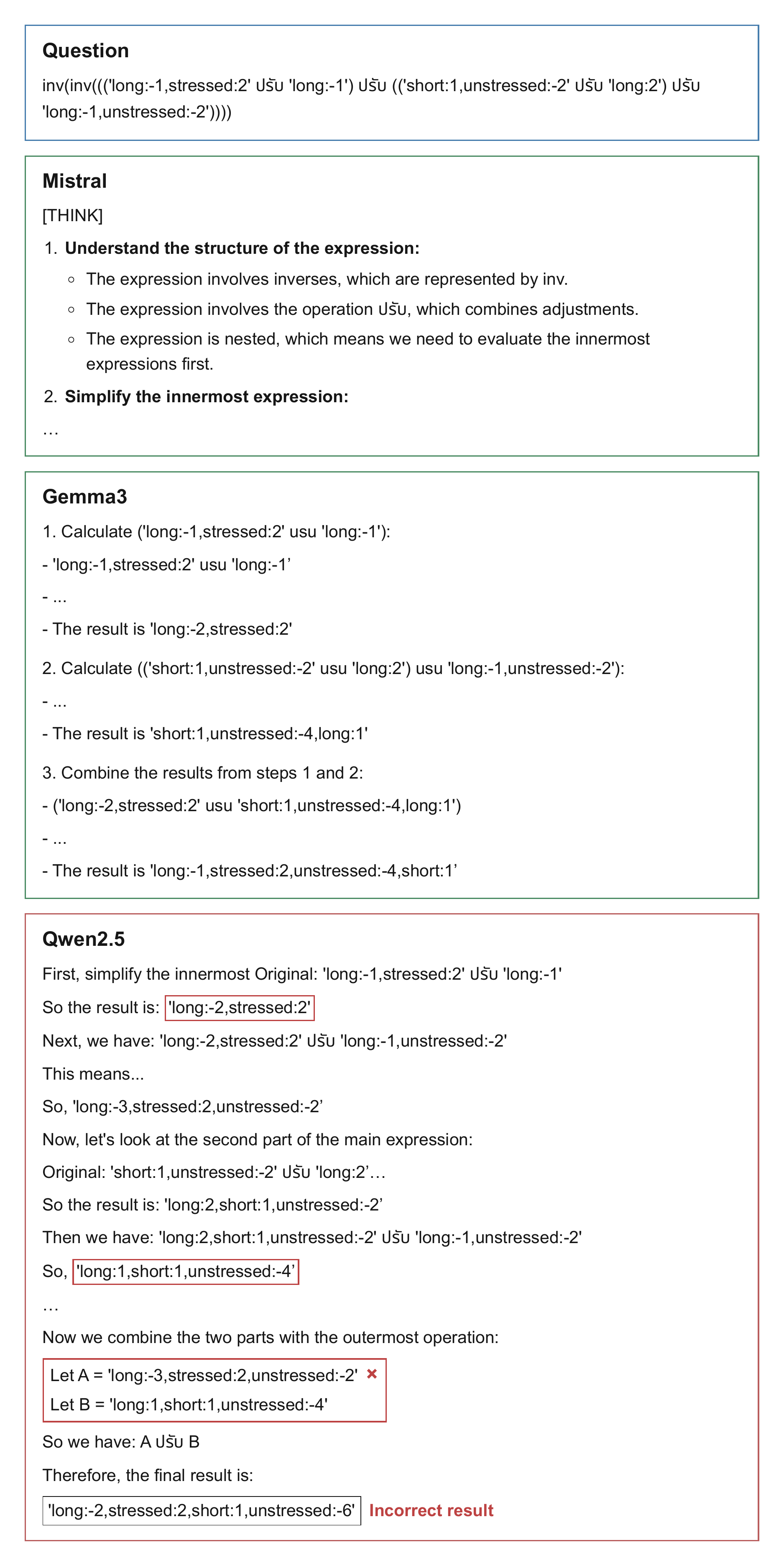}
    \phantomsubcaption
    \label{fig:rollout-new}
\end{subfigure}

\caption{
Learning dynamics and compositional coordination during RL. (a) Upper left: success distributions at RL steps 100 and 200 for questions with no successful pre-RL responses (0/8). (b) Lower left: corresponding distributions for questions with occasional pre-RL successes (1–2/8).  (c) Right: selected reasoning excerpts from Mistral, Gemma3 and Qwen2.5 on the same problem, contrasting explicit structural organization with wrong compositional routing.
}

\label{fig:rollout-distribution}
\end{figure}

%% file: sections/compositional_execution.tex
\section{Structural Coordination and RL Learnability}
\label{sec:execution}

\newcommand{\operand}[1]{%
  \text{\ttfamily\textquotesingle #1\textquotesingle}%
}
\newcommand{\usu}{\mathbin{\mathrm{usu}}}

To investigate the role of structural coordination in these differences, we examine qualitative coordination patterns, analyze first-error types and verified execution progress on shared difficult validation questions, and explore how coordination ambiguity may affect RL reinforcement. 

\subsection{Coordination Patterns in Reasoning Trajectories}
\label{sec:execution:qualitative}

Distinct coordination patterns emerge in the reasoning trajectories of different models on the same compositional algebra problem. 
These differences are visualized in the middle and right panels of Figure~\ref{fig:framework-overview}, where stronger RL responders exhibit more explicit coordination structures, while weaker responders rely more heavily on sequential local computation with less clearly stated subproblem dependencies.
We illustrate this contrast by comparing stronger RL responders, such as Mistral and Gemma3, with a weaker responder, Qwen2.5.

Consider the example in Figure~\ref{fig:rollout-distribution}(c),
which requires evaluating two subexpressions:
\[
\begin{aligned}
A &= \operand{long:-1,stressed:2}
     \usu \operand{long:-1},\\
B &= \bigl(
     \operand{short:1,unstressed:-2}
     \usu \operand{long:2}
     \bigr) \usu
     \operand{long:-1,unstressed:-2}.
\end{aligned}
\]
The model then needs to combine their results as
\(A \usu B\) and apply \(\operatorname{inv}\) twice
to obtain the final answer.

Mistral explicitly examines the algebraic operations and nested expression structure before computation, establishing an understanding of the required evaluation order. In other successful trajectories, Mistral also outlines the overall computation sequence using statements such as ``First, we combine ..., then use the result to compute ..., and finally ...'' before performing the actual calculations. Similarly, Gemma3 establishes an explicit coordination structure by solving the two subproblems sequentially in Steps 1 and 2, then combining their results in Step 3 with an explicit statement such as ``Combine the results from Steps 1 and 2 ...'', providing clear references for intermediate results and their dependencies.

In contrast, Qwen2.5 proceeds through successive local computations with less explicit coordination between subproblems, frequently using transitions such as ``So ...'' and ``Next, we have ...''. This places a greater burden on the final recombination step, which requires selecting the correct intermediate results. In this example, Qwen2.5 initially computes the correct result for A but subsequently combines it with \(\operand{long:-1,unstressed:-2}\), an operand belonging to the right subexpression, producing a misleading intermediate result. However, its computation of the right subexpression remains correct and is unaffected by this earlier mistake. During the final recombination of A and B, the model could still arrive at the correct answer by selecting the earlier correct result for A. Nevertheless, Qwen2.5 fails to distinguish the correct intermediate result from misleading alternatives.

Additional trajectory comparisons across all six evaluated models are provided in Appendix~\ref{app:additional-models-coordination}.

\subsection{Structural Errors and Verified Execution Progress}
\label{sec:length:progress}

We analyze the reasoning trajectories of Mistral, Qwen2.5, and Qwen3 on the same 400 difficult validation questions. As discussed in Section~\ref{sec:setup:execution}, the two primary first error types that hinder long-horizon compositional reasoning are local computation errors (M1) and structural errors (M2). We employ a GPT-6.1-sol agent via the Codex CLI to annotate reasoning trajectories, verify local computations using executable functions from AlgeScope's task generator, and assess structural errors. Beyond these two main error types, two common failure modes are also identified: response truncation at the maximum token limit without a final answer(M3), and incorrect answers produced without identifiable problem-solving progress(M4). We use C to denote correct answers without process errors and define verified execution progress $F$ as the number of subproblems correctly executed and integrated before the first adopted error or response termination. Detailed annotation criteria and verification procedures are provided in Appendix~\ref{app:annotation}.

\input{tables/first_error_types}

The results in Table~\ref{tab:first-errors} reveal that the substantial RL gains achieved by Mistral are accompanied by significant reductions in structural errors. The number of M2 errors decreases from 154 to 69 for Mistral, reflecting improvements in structural coordination. We also observe an unexpected increase in Mistral's M1 errors from 114 to 228, which does not indicate a decline in its atomic execution ability. 
The error transition matrix in Appendix~\ref{app:annotation} shows 34 M3-to-M1 and 36 M4-to-M1 transitions for Mistral after RL, accompanied by notable increases in mean $F$.
These transitions indicate that RL training enables Mistral to make progress on previously inaccessible problems, exposing more opportunities for M1 errors.

The limited effects of RL on the Qwen models are also evident. As shown in Table~\ref{tab:first-errors}, Qwen2.5 achieves modest reductions in M1 and M2 errors, with its mean $F$ increasing from 3.66 to 5.12. However, it still exhibits 140 structural errors after RL, substantially more than Mistral. Qwen3 even exhibits 21 more structural errors after RL despite a reduction in local computation errors. These results suggest that the Qwen models struggle to develop more stable coordination structures from successful trajectories during RL, with structural errors remaining a major bottleneck.

\subsection{How Coordination Ambiguity Hinders RL Reinforcement}
\label{sec:execution:theory}

\paragraph{Structural dependency ambiguity.}
Consider a reasoning trajectory consisting of subproblem executions $S_1,\ldots,S_T$, where $S_i$ produces an intermediate result $r_i$. An explicit coordination statement $N_{i\to j}$ specifies that $S_j$ depends on the result of $S_i$. We focus on trajectories lacking such explicit dependencies, where the model must recover the structural relationships from the preceding reasoning context.

To isolate this difficulty, consider two equally likely structural contexts, $A$ and $B$, with identical local computation records for $S_1,\ldots,S_{t-1}$ but different dependencies for $S_t$:
\begin{equation}
D_t^{(A)}=k,\qquad D_t^{(B)}=s,
\qquad k,s<t,\quad k\neq s,
\label{eq:dependency-aliasing-example}
\end{equation}
where $D_t$ denotes the index of the preceding subproblem whose result is required by $S_t$. Although the original problems contain the correct dependencies, the identical local computation records cannot distinguish them. Correct dependency selection therefore requires recovering the relevant structural information from earlier context.

\paragraph{Structural retrieval and state aliasing.}
Let $O_t$ denote the information effectively utilized when selecting the dependency for $S_t$. We assume that the relevant structural information is successfully retrieved with probability $\rho(\ell)$, where $\ell$ denotes its distance from the current coordination decision. When retrieval fails, the model relies on a shared local observation distribution $Q$ that cannot distinguish the two contexts. Accordingly,
\begin{equation}
P(O_t\mid c)
=
(1-\rho(\ell))Q
+\rho(\ell)P_c^{\mathrm{ret}},
\quad c\in\{A,B\},
\label{eq:structural-retrieval}
\end{equation}
where $P_c^{\mathrm{ret}}$ denotes the observation distribution under successful retrieval.

Let $Z_t=f(O_t)$ denote the effective coordination state, with $P_A=P(Z_t\mid A)$ and $P_B=P(Z_t\mid B)$. The following proposition characterizes how retrieval reliability limits the distinguishability of these states.

\begin{proposition}[Coordination-State Aliasing]
\label{prop:coord-state-aliasing}
Under the retrieval model in Eq.~\ref{eq:structural-retrieval}, the total variation distance between the coordination-state distributions satisfies
\begin{equation}
\mathrm{TV}(P_A,P_B)\leq\rho(\ell).
\label{eq:state-aliasing-tv}
\end{equation}
Consequently, the expected coordination accuracy of any policy selecting between the results of $S_k$ and $S_s$ under equally likely contexts satisfies
\begin{equation}
J_{\mathrm{coord}}
\leq\frac{1+\rho(\ell)}{2},
\qquad
P_{\mathrm{error}}
\geq\frac{1-\rho(\ell)}{2}.
\label{eq:state-aliasing-error}
\end{equation}
\end{proposition}

Thus, limited structural retrieval constrains the achievable coordination accuracy. If the effective state distributions remain fixed during RL, optimizing the dependency-selection policy alone cannot overcome this accuracy ceiling. The proof is provided in Appendix~\ref{app:coord-state-aliasing-proof}.

\paragraph{Cross-context gradient conflict.}
We further examine how state aliasing affects the reinforcement of correct coordination decisions. Let $a_t\in\{k,s\}$ denote the dependency selected for $S_t$, and define $q_w(z_t)=\pi_w(a_t=k\mid Z_t=z_t)$, where $z_t$ is a realization of the effective coordination state $Z_t$.

Since the correct dependency is $k$ in context $A$ and $s$ in context $B$, the expected coordination accuracy is
\begin{equation}
J_{\mathrm{coord}}(w)
=\frac12\mathbb E_{P_A}[q_w(Z_t)]
+\frac12\mathbb E_{P_B}[1-q_w(Z_t)].
\label{eq:coordination-objective}
\end{equation}
Under complete state aliasing, $P_A=P_B$, we obtain $J_{\mathrm{coord}}(w)=1/2$ and $\nabla_w J_{\mathrm{coord}}=0$. Thus, improving dependency selection in one context necessarily worsens it in the other, preventing consistent optimization under the fixed state representation.

We further examine the effect of coordination-state aliasing on group-relative policy gradients, following the advantage formulation in Section~\ref{sec:setup:training}.

\begin{proposition}[Cross-Context Gradient Cancellation]
\label{prop:grpo-gradient-cancellation}
Suppose contexts $A$ and $B$ occur with equal probability and exhibit complete state aliasing, $P_A=P_B$. Then their expected group-relative gradients satisfy
\begin{equation}
\mathbb E[\hat g_A]
=-\mathbb E[\hat g_B],
\qquad
\mathbb E[\hat g]=0.
\label{eq:grpo-gradient-cancellation}
\end{equation}
\end{proposition}

Therefore, even when successful coordination decisions can be sampled in both contexts, their reinforcement signals cancel in expectation under complete state aliasing. This prevents the dependency-selection policy from improving average coordination accuracy without resolving the underlying structural ambiguity. The proof and an extension to partial aliasing are provided in Appendix~\ref{app:grpo-aliasing-proof}.

%% file: tables/first_error_types.tex
\begin{table}[!htbp]
\centering
\caption{First-error categories and verified progress on 400 difficult
questions. Structured-SFT results are further analyzed in Section~\ref{sec:interventions}.}
\label{tab:first-errors}
\begingroup\footnotesize
\setlength{\tabcolsep}{3pt}
\renewcommand{\arraystretch}{1.20}
\begin{tabularx}{\linewidth}{@{}lYYYYYY@{}}
\toprule
Model / stage & M1 & M2 & M3 & M4 & C & Mean $F$ \\
\midrule
Mistral / pre & 114 & 154 & 58 & 69 & 5 & 0.80  \\
\rowcolor{gray!15}Mistral / RL200 & 228 & 69 & 41 & 2 & 60 & 5.94 \\
\addlinespace[2pt]
Qwen2.5 / pre & 215 & 156 & 26 & 1 & 2 & 3.66 \\
\rowcolor{gray!15}Qwen2.5 / RL200 & 210 & 140 & 23 & 1 & 26 & 5.12  \\
\addlinespace[2pt]
Qwen3 / pre & 205 & 144 & 49 & 0 & 2 & 4.05  \\
\rowcolor{gray!15}Qwen3 / RL200 & 178 & 165 & 34 & 1 & 22 & 5.02 \\
\addlinespace[2pt]
Qwen2.5 structure SFT / pre & 238 & 76 & 2 & 0 & 84 & 7.51  \\
\rowcolor{gray!15}Qwen2.5 structure SFT / RL200 & 242 & 67 & 2 & 0 & 89 & 7.68 \\
\addlinespace[2pt]
Qwen3 structure SFT / pre & 247 & 84 & 0 & 0 & 69 & 6.37  \\
\rowcolor{gray!15}Qwen3 structure SFT / RL200 & 247 & 81 & 0 & 0 & 72 & 6.40 \\

\bottomrule
\end{tabularx}
\endgroup
\end{table}

%% file: sections/compositional_interventions.tex
\section{Probing Coordination Through Structural Interventions}
\label{sec:interventions}

\input{figures/training_interventions}

To further investigate the role of structural coordination in compositional reasoning and RL learnability, we conduct two complementary interventions: external oracle routing and structured CoT supervision (Figure~\ref{fig:training-interventions}).

\paragraph{Oracle-routed execution.}
We evaluate the models' performance with oracle-provided coordination structures. A complete compositional problem is divided into multiple subproblems to be solved independently, and the model proceeds to the next subproblem only after correctly solving the preceding one. The \textbf{Atomic} score in Table~\ref{tab:oracle-routing} measures the models' ability to execute individual atomic computations, while the \textbf{Oracle-routed} score measures their success rate on complete compositional problems with external oracle routing.

\input{tables/oracle_routing}
The results reveal that the Qwen models possess sufficient atomic execution capabilities to solve AlgeScope problems, with Qwen2.5 and Qwen3 achieving oracle-routed success rates of 64.53\% and 61.60\% before RL training. However, their end-to-end accuracy remains below 35\% without external coordination, highlighting their difficulty in autonomously coordinating dependent subproblems. The limited RL gains in both Atomic and Oracle-routed scores further suggest that the lack of coordination capabilities not only hinders the development of more stable compositional structures but also limits improvements in atomic execution capabilities.

\paragraph{Structured CoT supervision.}

To examine whether improving explicit coordination through supervision can enhance subsequent RL learnability, we construct 7,164 pairs of ordinary and structured CoT trajectories for the same questions and intended computations. The structured trajectories additionally track and update the remaining problem after each subproblem operation. Starting from the corresponding Qwen base models, we perform 560 SFT updates for each supervision setting and report the results in Table~\ref{tab:trajectory-sft}.

Compared with ordinary SFT, structured SFT substantially improves the Qwen models' performance on difficulty-OOD validation problems. Specifically, Qwen2.5's pre-RL OOD accuracy increases from 21.02\% to 41.55\%, while its ID accuracy increases only from 62.83\% to 65.58\%. Qwen3 exhibits a similar pattern, with OOD accuracy increasing from 16.77\% to 35.51\%. These larger OOD improvements suggest that updating the remaining problem after each subproblem operation is particularly beneficial for longer compositions.
We also observe that the structurally supervised Qwen models adopt a consistent compute-then-update reasoning pattern and exhibit fewer M2 errors than their standard warm-up counterparts (76 vs.\ 156 for Qwen2.5 and 84 vs.\ 144 for Qwen3; Table~\ref{tab:first-errors}). This provides further evidence that structural supervision can improve the organization and maintenance of intermediate reasoning states.

Nevertheless, these improvements in compositional execution do not translate into substantial additional RL gains, with only +1.83 pp for Qwen2.5 and +0.80 pp for Qwen3 after structured SFT. Acquiring more explicit coordination behaviors through supervision is therefore insufficient to restore strong RL responsiveness. We further evaluate Qwen2.5-32B-Instruct, which has undergone extensive general-purpose post-training, and observe similarly limited RL gains. This suggests that post-training interventions may struggle to overcome coordination limitations rooted in pretraining.

%% file: figures/training_interventions.tex
\begin{figure}[!htbp]
\centering

\includegraphics[
    width=0.9\textwidth
]{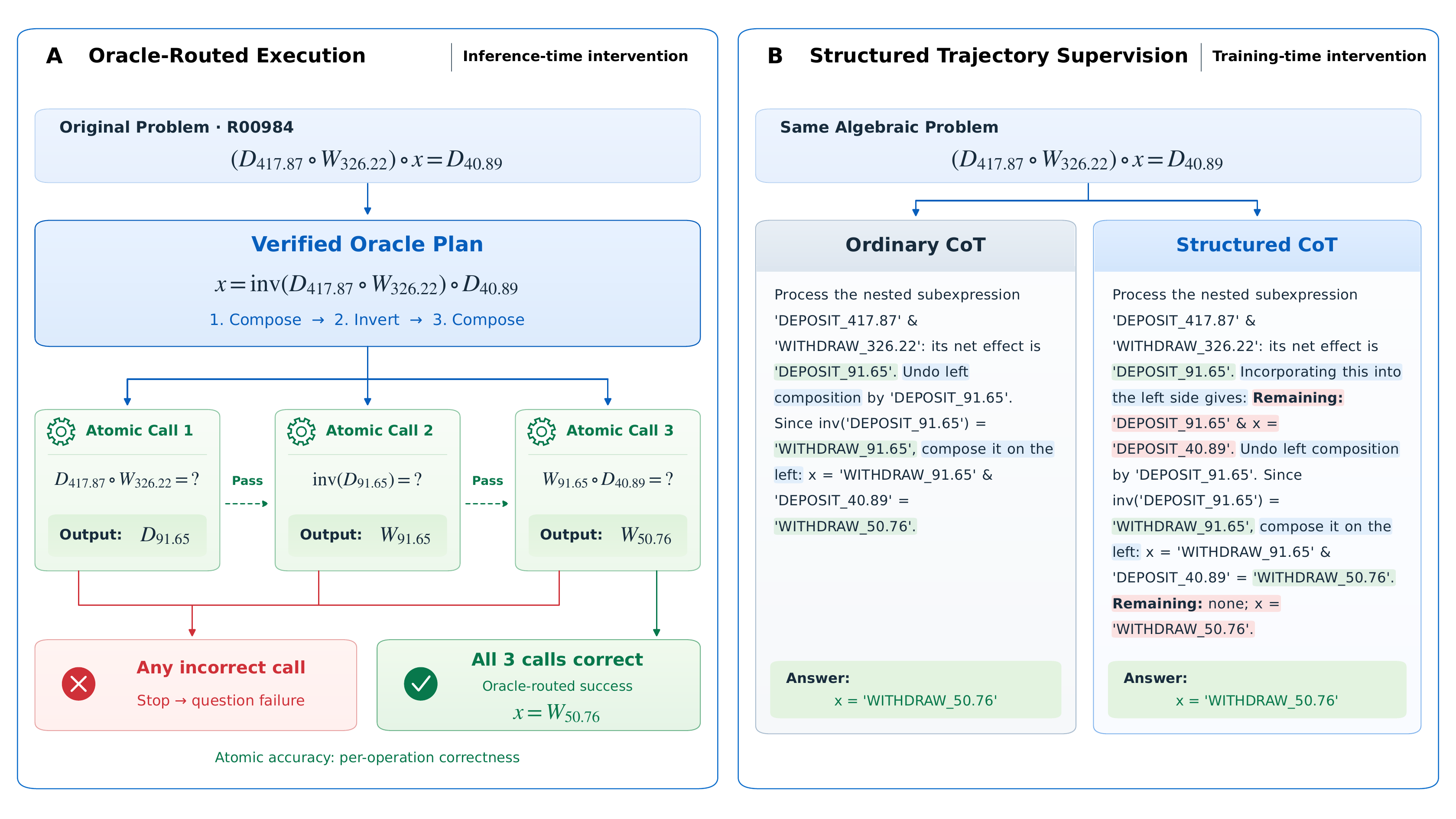}

\caption{
Oracle routing and structured supervision. (a) Left: Example of oracle routing evaluation (b) Right: Example of ordinary and structured CoT supervision for the same problem. 
}

\label{fig:training-interventions}
\end{figure}

%% file: tables/oracle_routing.tex
\begin{table}[!htbp]
\centering
\caption{
Atomic execution, oracle-routed execution, and
end-to-end reasoning before and after RL.
Results are reported in percentages (\%);
gains are in percentage points (pp).
}
\label{tab:oracle-routing}

\begingroup
\footnotesize
\setlength{\tabcolsep}{3pt}
\renewcommand{\arraystretch}{1.15}

\begin{tabular*}{0.96\textwidth}{
@{\extracolsep{\fill}}lrrrrrrrrr@{}
}
\toprule

&
\multicolumn{3}{c}{Atomic (\%)} &
\multicolumn{3}{c}{Oracle-routed (\%)} &
\multicolumn{3}{c}{End-to-end (\%)} \\

\cmidrule(lr){2-4}
\cmidrule(lr){5-7}
\cmidrule(l){8-10}

Model / Initialization
& Pre & RL200 & $\Delta$
& Pre & RL200 & $\Delta$
& Pre & RL200 & $\Delta$ \\

\midrule

Qwen2.5 / warm-up
& 88.66 & 89.55 & +0.89
& 64.53 & 65.50 & +0.97
& 31.42 & 34.82 & +3.40 \\

Qwen3 / warm-up
& 88.33 & 88.65 & +0.32
& 61.60 & 63.40 & +1.80
& 32.30 & 34.43 & +2.13 \\

\bottomrule
\end{tabular*}

\par\smallskip

\endgroup
\end{table}

%% file: sections/discussion.tex
\input{tables/trajectory_sft_results}
\section{Conclusion}
\label{sec:conclusion}

Through controlled experiments on AlgeScope, we reveal substantial model-dependent differences in RL gains that cannot be fully explained by conventional pre-RL indicators or successful trajectory availability. We further highlight the importance of structural coordination in discovering and consolidating successful reasoning behaviors and demonstrate how coordination ambiguity can hinder RL reinforcement. Despite improvements in compositional reasoning performance, the examined post-training interventions fail to overcome limited RL responsiveness. These findings suggest that coordination-related RL learnability may depend on capabilities shaped during pretraining.

%% file: tables/trajectory_sft_results.tex
\begin{table}[!htbp]
\centering
\caption{Accuracy before and after RL under warm-up, ordinary-SFT, and
structured-SFT initializations (\%).}
\label{tab:trajectory-sft}

\begingroup
\footnotesize
\setlength{\tabcolsep}{4pt}
\renewcommand{\arraystretch}{1.20}

\begin{tabular*}{0.85\textwidth}{@{\extracolsep{\fill}}lcrrrrrr@{}}
\toprule
\multirow{2}{*}{Condition}
& \multirow{2}{*}{\shortstack{Paired SFT\\steps / epochs}}
& \multicolumn{3}{c}{Pre-RL (\%)}
& \multicolumn{3}{c}{Post-RL (\%)}
\\

\cmidrule(lr){3-5}
\cmidrule(lr){6-8}

&  & Overall & ID & OOD
    & Overall & ID & OOD \\
\midrule

Qwen2.5 / warm-up
& 0 / 0 
& 31.42 & 59.59 & 21.49
& 34.82 & 66.94 & 23.50
 \\

Qwen2.5 / ordinary
& 560 / 10 
& 31.67 & 62.83 & 21.02
& 33.83 & 63.35 & 23.75
 \\

Qwen2.5 / structured
& 560 / 10 
& 47.67 & 65.58 & \textbf{41.55}
& 49.50 & 67.02 & \textbf{43.52}
 \\

\midrule
Qwen2.5 Instruct / warm-up 
& 0 / 0
& 30.47 & 64.40 & 18.87
& 35.70 & 71.20 & 23.57 
\\

\midrule

Qwen3 / warm-up
& 0 / 0 
& 32.30 & 62.04 & 21.82
& 34.43 & 65.31 & 23.55
\\

Qwen3 / ordinary
& 560 / 10 
& 28.23 & 61.78 & 16.77
& 27.73 & 63.48 & 15.52 
\\

Qwen3 / structured
& 560 / 10 
& 42.60 & 63.35 & \textbf{35.51}
& 43.40 & 65.58 & \textbf{35.82}
 \\

\bottomrule
\end{tabular*}
\endgroup
\end{table}

%% file: sections/references_placeholder.tex
\clearpage
\bibliographystyle{plainnat}
\bibliography{ref}

%% file: sections/appendix_outline.tex
\input{sections/appx_A}

\input{sections/appx_B}
\input{sections/appx_C}

\input{sections/appx_D}

\input{sections/appx_E}

\input{sections/appx_F}

%% file: sections/appx_A.tex
\section{Task Construction and Generalization Settings}
\label{app:generation}

\subsection{Algebraic Rule Templates and Task Generation}

AlgeScope is constructed from 30 executable algebraic
rule templates, covering cyclic groups, direct products,
vector addition, financial transactions, permutations,
affine transformations, and action sequences.
Each template specifies a carrier set with valid element
representations, an operation signature with executable
semantics, and natural-language definitions and computation
rules. The same underlying operations are used to
generate questions and compute their reference answers.

We construct three types of reasoning tasks.
For an expression $E$ composed of elements and algebraic
operations, \emph{expression evaluation} asks the model
to compute $E(a_1,\ldots,a_d)$.
\emph{Single-unknown equation solving} replaces one
operand with an unknown $x$ and provides the resulting
element $b$, requiring the model to solve
$E(a_1,\ldots,x,\ldots,a_d)=b$.
\emph{Systems of equations} jointly constrain two
unknowns through two expressions, typically with one
equation involving a single unknown and another
involving both. For evaluation tasks, reference answers
are obtained by executing the generated expressions.
For equation-solving tasks, satisfying assignments
are sampled before constructing the corresponding
right-hand sides.

\subsection{Deductive and Inductive Prompt Formats}

\begin{figure*}[t]
\centering

\includegraphics[
    width=0.95\textwidth
]{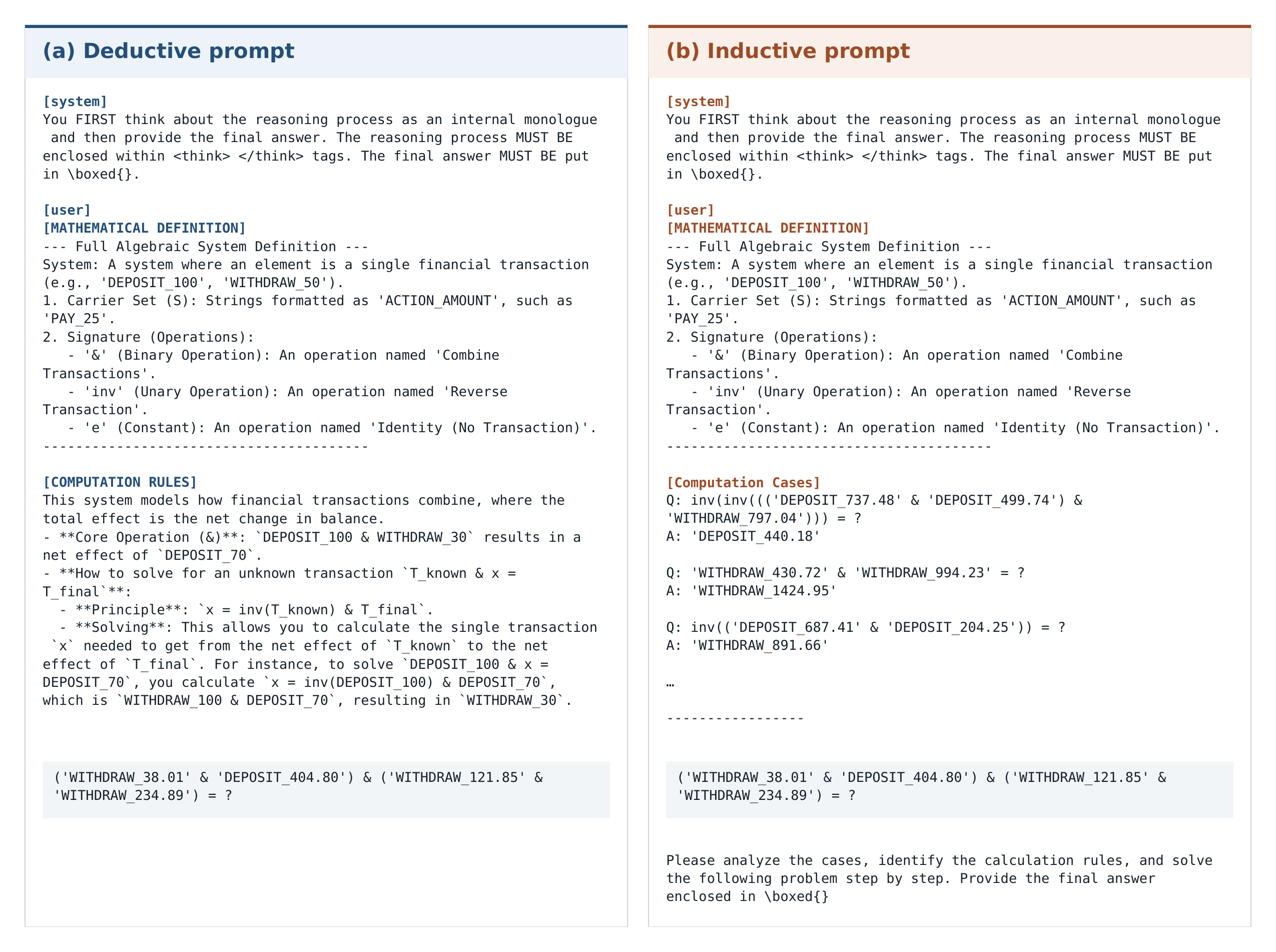}

\caption{
Comparison of deductive and inductive prompt formats for the same algebraic question. 
}

\label{fig:prompt-comparison}
\end{figure*}

We construct paired deductive and inductive inputs
using the same algebraic template and target question as shown in Figure~\ref{fig:prompt-comparison},
while varying how the computation rules are presented.
Deductive prompts explicitly describe the algebraic
operations and their application rules. Inductive
prompts retain the carrier-set definition and operation
signature but replace explicit computation rules with
ten input--answer demonstrations drawn from the same
template and task type. The demonstrations provide
final answers without intermediate reasoning traces.

\subsection{Difficulty Extrapolation and Symbolic Remapping}

\paragraph{Difficulty extrapolation.}
Task difficulty is parameterized by the number
$d$ of operand occurrences in an expression,
including unknown variables. Expressions are
recursively constructed according to
\begin{equation}
E ::= a \mid f(E_1,E_2)
       \mid \operatorname{inv}(E),
\qquad a\in S,
\end{equation}
where $S$ is the carrier set and $f$ denotes
the template's binary operation.
Increasing $d$ introduces additional operand
occurrences and binary compositions while
preserving the underlying algebraic rules.

\paragraph{Symbolic context shifts.}
Context-OOD evaluation modifies the symbolic
representation of a problem without changing
its algebraic semantics or compositional structure.
For each template, we apply a bijective
element encoding $\phi:S\rightarrow\widetilde{S}$
and consistently rename its operations,
inverse, identity, and variables. The transformed
binary operation is defined by
\begin{equation}
\widetilde f(u,v)
=
\phi\left(
f\left(\phi^{-1}(u),\phi^{-1}(v)\right)
\right).
\end{equation}
Thus, every operation in the remapped
representation corresponds to the same
computation in the original algebraic system.

%% file: sections/appx_B.tex
\section{Training and Evaluation Protocols}
\label{app:protocol}

\FloatBarrier
\subsection{Model Configurations and Evaluation Splits}

We evaluate six pretrained models of comparable total
parameter scale: Qwen2.5-32B, Qwen3-30B-A3B,
Mistral-Small-24B, GLM-4-32B, Gemma-3-27B, and
OLMo-3-32B. All models use
their corresponding public Base or pretrained revisions.
These models include both dense and mixture-of-experts
architectures, and comparable total parameter counts
do not imply identical activated parameter counts.

We distinguish three training stages:
\emph{Base}, the original pretrained checkpoint;
\emph{Pre-RL}, the checkpoint following task-specific
rejection-sampling fine-tuning (RFT); and
\emph{RL200}, the checkpoint after 200 RL updates.
The general reasoning and logic benchmarks evaluate
the raw Base models, whereas AlgeScope generalization
results compare Pre-RL and RL200.

The training pool contains 90,000 problems
with difficulties 2--5, while the full validation set
contains 3,000 problems spanning difficulties 2--17.
We define difficulty-ID as 2--5 and difficulty-OOD
as 6--17. The full validation set contains 764 ID
and 2,236 OOD problems. Accuracy is computed over
individual questions, so the overall score is
weighted by the corresponding partition sizes
rather than averaging ID and OOD scores equally.

\FloatBarrier
\subsection{RFT Warm-up and RL Training Configurations}

\paragraph{RFT warm-up.}
Before RL, each model undergoes task-specific
rejection-sampling fine-tuning using correct
trajectories sampled from its own Base checkpoint.
The newer RFT collection protocol draws 9,000
difficulty-2 training questions and samples
16 candidate responses per question with
temperature 0.6 and a maximum of 2,048 output tokens.
At most one valid, correctly answered trajectory
is retained per question.

The resulting model-specific trajectories are used
for full-parameter supervised fine-tuning.
The warm-up protocol uses 64 optimizer updates,
global batch size 128, AdamW, a peak learning rate
of $10^{-5}$, and BF16 precision. 

\paragraph{RL training.}
All models are evaluated under a common nominal
budget of 200 RL steps. Each step samples 128
training questions, generates eight responses
per question, and performs one PPO epoch.
The PPO mini-batch contains eight questions
(64 responses), yielding 16 optimizer updates
per RL step. The nominal training budget is
therefore 204,800 sampled responses and
3,200 optimizer updates per model.

We use outcome-based rewards and group-relative
advantages. For a question with rewards
$\{r_i\}_{i=1}^{8}$, the advantage is
\begin{equation}
    A_i = r_i - \frac{1}{8}\sum_{j=1}^{8}r_j,
\end{equation}
without additional division by the group reward
standard deviation. The common RL configuration
uses AdamW with learning rate $10^{-6}$,
one PPO epoch, token-mean loss aggregation,
and no explicit KL penalty or entropy bonus.

\begin{table}[H]
\centering
\caption{Common nominal RL training configuration
on AlgeScope. Historical implementation-specific
differences are described in the text.}
\label{tab:appendix-training}
\small
\setlength{\tabcolsep}{30pt}
\begin{tabular}{@{}ll@{}}
\toprule
Configuration & Value \\
\midrule
RL steps & 200 \\
Questions per step & 128 \\
Rollouts per question & 8 \\
PPO mini-batch & 8 questions \\
PPO epochs & 1 \\
Optimizer updates per step & 16 \\
Learning rate & $1\times10^{-6}$ \\
Rollout temperature & 1.0 \\
Rollout top-$p$ & 1.0 \\
Maximum response length & 8,192 tokens \\
Advantage normalization & Mean centering only \\
Loss aggregation & Token mean \\
KL penalty / entropy bonus & Disabled \\
\bottomrule
\end{tabular}
\end{table}

\FloatBarrier
\subsection{General Benchmark Evaluation}

To contextualize AlgeScope performance, we evaluate
all six raw Base models on three general reasoning
benchmarks (MMLU-Pro, GPQA, and BBH) and three
logic benchmarks (GSM-Symbolic, ZebraLogic, and
KOR-Bench). The evaluation datasets and few-shot
configurations are summarized in
Table~\ref{tab:general-eval-protocol}.
All six benchmarks use greedy decoding
($T=0$) with up to 4,096 generated tokens
and a maximum context length of 16,384 tokens.
We use the same frozen task-specific prompts
and scoring procedures across models.

\begin{table}[H]
\centering
\caption{General benchmark evaluation settings.
All benchmarks use greedy chain-of-thought
completion on the raw Base checkpoints.}
\label{tab:general-eval-protocol}
\small
\setlength{\tabcolsep}{30pt}
\begin{tabular}{@{}llrr@{}}
\toprule
Category & Benchmark & Questions & Shots \\
\midrule
Reasoning & MMLU-Pro & 12,032 & 5 \\
Reasoning & GPQA & 448 & 5 \\
Reasoning & BBH & 6,511 & 3 \\
\midrule
Logic & GSM-Symbolic & 5,000 & 8 \\
Logic & ZebraLogic & 1,000 & 1 \\
Logic & KOR-Bench & 1,250 & 3 \\
\bottomrule
\end{tabular}
\end{table}

We report the unweighted mean of the three
benchmark-level scores within each category,
denoted as \emph{Reasoning Avg.} and
\emph{Logic Avg.}, respectively. Individual
benchmarks retain their native aggregation
rules, including task-level macro averaging
for BBH and category-level macro averaging
for KOR-Bench. 

\FloatBarrier
\subsection{Decoding and Sampling Configurations}

\paragraph{Greedy accuracy.}
AlgeScope validation uses greedy decoding
($T=0$), with one response per question
and a maximum of 8,192 generated tokens.
We report the proportion of correctly answered
questions separately for ID, OOD, and the
complete evaluation set.

\paragraph{Sampling-based metrics.}
We additionally evaluate average@8 and pass@32
to distinguish average sampled performance
from finite-budget solution availability.
Both use temperature 0.6 and top-$p$ 1.0,
with a maximum of 8,192 generated tokens
per response.

For average@8, each question receives exactly
eight independent samples. The reported score
is the mean correctness across all samples
and questions:
\begin{equation}
    \mathrm{average@8}
    = \frac{1}{8N}
      \sum_{i=1}^{N}\sum_{j=1}^{8}r_{ij}.
\end{equation}

For pass@32, each question receives up to
32 samples and is considered covered if at
least one response is correct:
\begin{equation}
    \mathrm{pass@32}
    = \frac{1}{N}\sum_{i=1}^{N}
      \mathbb{I}\!\left[
      \exists j\leq 32:\ r_{ij}=1
      \right].
\end{equation}
\FloatBarrier

%% file: sections/appx_C.tex
\Needspace{16\baselineskip}

\section{Supplementary RL Generalization Results}
\label{app:extended}

This appendix provides supplementary analyses of model-dependent RL generalization, including inductive evaluation, training rollout statistics, learning dynamics, and model-scale comparisons. These analyses complement the main findings in Section~\ref{sec:generalization}.

\FloatBarrier

\subsection{Inductive Generalization}

We extend the deductive evaluation to inductive rule presentation, where explicit computation rules are replaced with input--answer demonstrations. As shown in Table~\ref{tab:generalization}, substantial model-dependent differences in RL gains persist under this setting. Mistral achieves considerably larger improvements than the Qwen models.

\begin{table}[H]
\centering

\caption{Inductive generalization before and after RL training. Accuracy is reported in \%, and overall RL gains in percentage points (pp).}
\label{tab:generalization}
\begingroup\footnotesize
\setlength{\tabcolsep}{3pt}
\renewcommand{\arraystretch}{1.12}
\begin{tabularx}{\linewidth}{@{}llYYYY@{}}
\toprule
Model & Stage & ID & OOD & Overall & $\Delta$ Overall (pp) \\
\midrule

Mistral-Small-24B & Pre-RL & 22.25 & 3.09 & 7.97 &  \\
 & \cellcolor{gray!15}RL200 & \cellcolor{gray!15}60.73 & \cellcolor{gray!15}29.11 & \cellcolor{gray!15}37.17 & +29.20 \\
\addlinespace[3pt]
GLM-4-32B & Pre-RL & 32.33 & 6.35 & 12.97 &  \\
 & \cellcolor{gray!15}RL200 & \cellcolor{gray!15}49.21 & \cellcolor{gray!15}14.22 & \cellcolor{gray!15}23.13 & +10.17 \\
\addlinespace[3pt]
Qwen2.5-32B & Pre-RL & 26.18 & 5.86 & 11.03 &  \\
 & \cellcolor{gray!15}RL200 & \cellcolor{gray!15}41.49 & \cellcolor{gray!15}11.67 & \cellcolor{gray!15}19.27 & +8.23 \\
\addlinespace[3pt]
Qwen3-30B-A3B & Pre-RL & 32.98 & 7.69 & 14.13 &  \\
 & \cellcolor{gray!15}RL200 & \cellcolor{gray!15}41.88 & \cellcolor{gray!15}11.72 & \cellcolor{gray!15}19.40 & +5.27 \\

\bottomrule
\end{tabularx}
\endgroup
\end{table}

\FloatBarrier

\subsection{Sampling Coverage and Training Rollout Statistics}

To examine the availability of effective training signals, we sample eight responses per question on 480 shared training questions before RL. Table~\ref{tab:training_signals} reports the proportions of all-incorrect, mixed-reward, and all-correct rollout groups, along with the mean within-group reward variance. Under binary rewards with group-mean centering, only mixed-reward groups produce nonzero group-relative advantages.

Qwen2.5 and Qwen3 exhibit the highest proportions of mixed-reward groups (62.08\% and 63.33\%), exceeding Mistral's 52.92\%. They also show higher mean reward variances (0.1100 and 0.1167) than Mistral (0.0968), despite achieving substantially smaller RL gains. These results indicate that neither the availability nor the variability of initial reward signals alone can explain the divergent RL improvements across models.

\begin{table}[!htbp]
\centering
\caption{
Pre-RL reward-group statistics on 480 shared training
questions with eight rollouts per question.
All Wrong, Mixed, and All Correct denote the percentages
of groups with zero, one to seven, and eight successful
rollouts, respectively.
Mean Variance is the average within-group population
variance of binary rewards.
}
\label{tab:training_signals}

\begingroup
\footnotesize
\setlength{\tabcolsep}{5pt}
\renewcommand{\arraystretch}{1.20}

\begin{tabular*}{\textwidth}{
@{\extracolsep{\fill}}lrrrr@{}
}
\toprule

Model
& All Wrong (\%)
& Mixed (\%)
& All Correct (\%)
& Mean Variance \\

\midrule

Mistral-Small-24B
& 42.92 & 52.92 & 4.17 & 0.096777 \\

Gemma-3-27B
& 47.50 & 49.79 & 2.71 & 0.089193 \\

OLMo-3-32B
& 38.54 & 60.83 & 0.63 & 0.107878 \\

GLM-4-32B
& 35.63 & 58.33 & 6.04 & 0.105762 \\

Qwen2.5-32B
& 20.63 & 62.08 & 17.29 & 0.110026 \\

Qwen3-30B-A3B
& 18.13 & 63.33 & 18.54 & 0.116667 \\

\bottomrule
\end{tabular*}
\endgroup
\end{table}

\FloatBarrier
\subsection{Learning Curves and Response Length}

\begin{figure}[H]
\centering
\includegraphics[
    width=0.95\textwidth
]{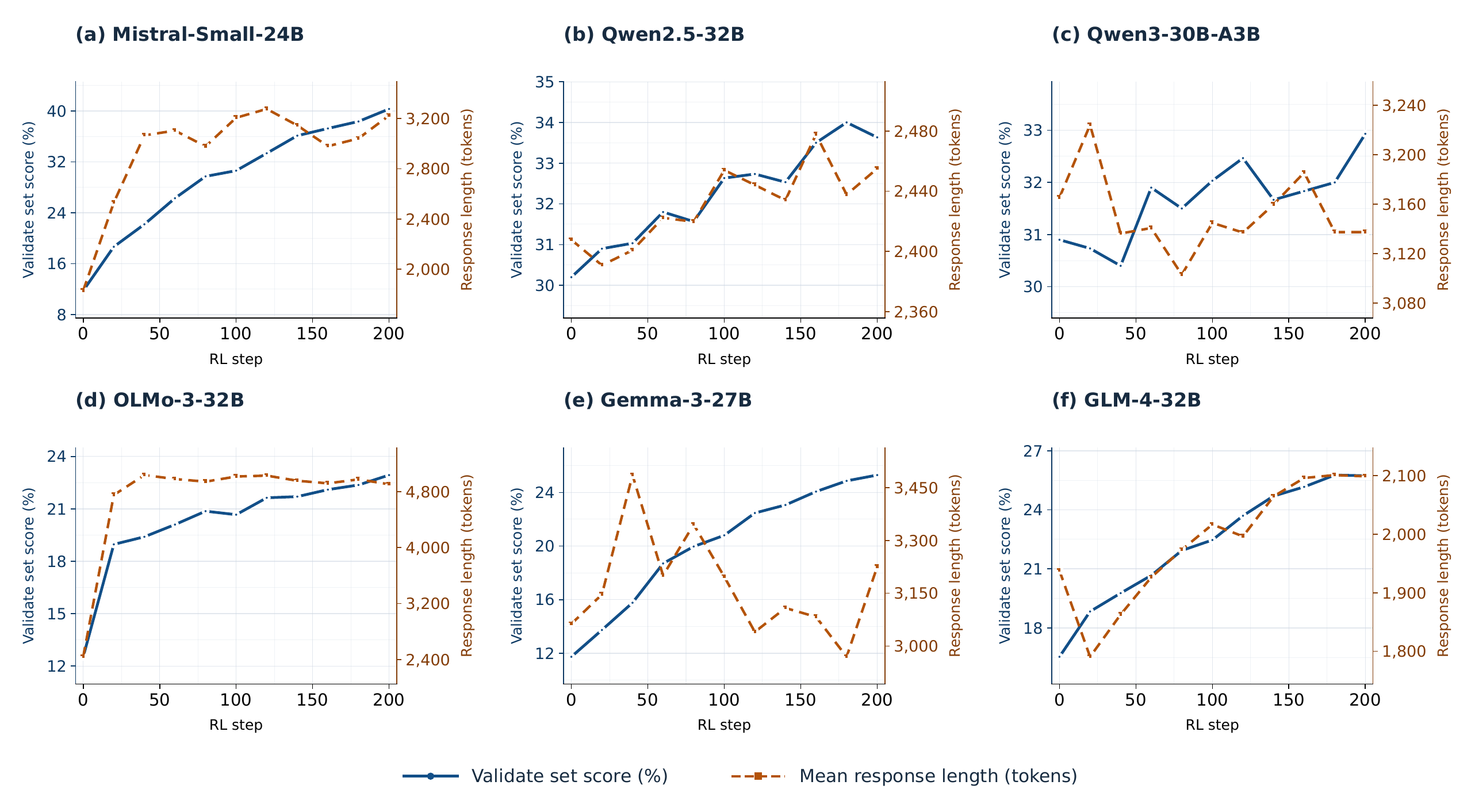}

\caption{
Deductive RL learning dynamics across different models. Blue curves represent validation accuracy (left axes), while orange curves represent response length (right axes).
}
\label{fig:model-generalization}
\end{figure}

Figure~\ref{fig:model-generalization} presents the evolution of validation accuracy and response length throughout RL training, complementing the endpoint comparisons in the main text.

\FloatBarrier

\FloatBarrier
\subsection{Limited RL Responsiveness Across Qwen Model Scales}

We further examine whether limited RL responsiveness persists across different model scales within the Qwen families. As shown in Table~\ref{tab:model-size}, Qwen2.5 models ranging from 3B to 32B achieve overall RL gains of only 0.09--4.26 percentage points, while Qwen3 models ranging from 4B to 30B-A3B improve by 1.19--3.97 percentage points. Despite substantial differences in initial performance, all evaluated Qwen models exhibit limited RL improvements, particularly on OOD questions, where gains remain below 3.34 percentage points. These findings indicate that increasing model scale alone does not eliminate the limited RL responsiveness observed in the Qwen families.

\begin{table}[H]
\centering
\caption{RL generalization across Qwen2.5 and Qwen3 model scales after warm-up SFT. Accuracy is reported in \%, and RL gains in percentage points (pp). }
\label{tab:model-size}
\begingroup\footnotesize
\setlength{\tabcolsep}{3pt}
\renewcommand{\arraystretch}{1.12}
\begin{tabularx}{\linewidth}{@{}llYYYYYY@{}}
\toprule
& & \multicolumn{3}{c}{Accuracy (\%)} & \multicolumn{3}{c}{RL gain (pp)} \\
\cmidrule(lr){3-5}\cmidrule(l){6-8}
Model & Stage & \shortstack{Overall} & ID & OOD & $\Delta_{\rm Overall}$ & $\Delta_{\rm ID}$ & $\Delta_{\rm OOD}$ \\
\midrule
Qwen2.5-3B & Pre-RL & 7.97 & 21.03 & 3.61 & & & \\
 & \cellcolor{gray!15}RL200 & \cellcolor{gray!15}8.06 & \cellcolor{gray!15}22.85 & \cellcolor{gray!15}3.13 & +0.09 & +1.82 & -0.48 \\
\addlinespace[3pt]
Qwen2.5-7B & Pre-RL & 13.30 & 35.28 & 5.97 & & & \\
 & \cellcolor{gray!15}RL200 & \cellcolor{gray!15}15.88 & \cellcolor{gray!15}39.94 & \cellcolor{gray!15}7.86 & +2.58 & +4.66 & +1.89 \\
\addlinespace[3pt]
Qwen2.5-14B & Pre-RL & 20.74 & 50.20 & 10.93 & & & \\
 & \cellcolor{gray!15}RL200 & \cellcolor{gray!15}24.07 & \cellcolor{gray!15}54.71 & \cellcolor{gray!15}13.86 & +3.33 & +4.51 & +2.93 \\
\addlinespace[3pt]
Qwen2.5-32B & Pre-RL & 31.42 & 59.59 & 21.49 & & & \\
 & \cellcolor{gray!15}RL200 & \cellcolor{gray!15}34.82 & \cellcolor{gray!15}66.94 & \cellcolor{gray!15}23.50 & +3.40 & +7.35 & +2.01 \\
\addlinespace[1pt]
\midrule
\addlinespace[1pt]
Qwen3-4B & Pre-RL & 19.56 & 47.06 & 10.40 & & & \\
 & \cellcolor{gray!15}RL200 & \cellcolor{gray!15}21.90 & \cellcolor{gray!15}51.96 & \cellcolor{gray!15}11.88 & +2.34 & +4.90 & +1.49 \\
\addlinespace[3pt]
Qwen3-8B & Pre-RL & 23.97 & 53.75 & 14.04 & & & \\
 & \cellcolor{gray!15}RL200 & \cellcolor{gray!15}25.16 & \cellcolor{gray!15}54.99 & \cellcolor{gray!15}15.22 & +1.19 & +1.23 & +1.18 \\
\addlinespace[3pt]
Qwen3-14B & Pre-RL & 29.09 & 60.79 & 18.52 & & & \\
 & \cellcolor{gray!15}RL200 & \cellcolor{gray!15}33.06 & \cellcolor{gray!15}66.65 & \cellcolor{gray!15}21.86 & +3.97 & +5.86 & +3.34 \\
\addlinespace[3pt]
Qwen3-30B-A3B & Pre-RL & 32.30 & 62.04 & 21.82 & & & \\
 & \cellcolor{gray!15}RL200 & \cellcolor{gray!15}34.43 & \cellcolor{gray!15}65.31 & \cellcolor{gray!15}23.55 & +2.13 & +3.27 & +1.73 \\
\bottomrule
\end{tabularx}
\endgroup
\end{table}

\FloatBarrier
\subsection{Additional RL Evaluation on SynLogic}
\label{app:synlogic}

To examine whether the limited RL responsiveness of Qwen2.5 extends beyond AlgeScope, we conduct additional experiments on SynLogic~\citep{synlogic}. We use a newly synthesized subset of 12 logic task types, including Dyck-language reasoning, spatial reasoning, Sudoku, and cryptarithms. The dataset contains 9,000 warm-up questions, 90,000 RL training questions, and 3,000 independently generated in-domain validation questions, with 250 questions per task.

Starting from its base checkpoint, Qwen2.5-32B undergoes rejection-sampling fine-tuning (RFT) for 64 updates, followed by 200 GRPO training steps. As shown in Table~\ref{tab:synlogic-generalization}, Qwen2.5 improves from 19.70\% to only 21.30\% after RL (+1.60 pp). The limited RL responsiveness of Qwen2.5 is also observed on a distinct logic reasoning benchmark.

\begin{table}[H]
\centering
\caption{RL performance on SynLogic fresh-12. Accuracy (\%) is evaluated on the same 3,000 independently generated in-domain validation questions. Pre-RL denotes the model after SynLogic-specific RFT64; gains are in percentage points (pp).}
\label{tab:synlogic-generalization}
\begingroup\footnotesize
\setlength{\tabcolsep}{4pt}
\renewcommand{\arraystretch}{1.12}
\begin{tabularx}{\linewidth}{@{}lYYY@{}}
\toprule
Model & Pre-RL (\%) & RL200 (\%) & $\Delta$ (pp) \\
\midrule
Qwen2.5-32B & 19.70 & \cellcolor{gray!15}21.30 & +1.60 \\
\bottomrule
\end{tabularx}
\endgroup
\end{table}

%% file: sections/appx_D.tex
\Needspace{12\baselineskip}
\section{Execution Analysis and Trajectory Annotation}
\label{app:annotation}

This appendix describes the trajectory annotation criteria and verification procedures underlying the execution analysis in Section~\ref{sec:execution}. We distinguish local computation errors from structural coordination failures and measure verified execution progress before the first adopted error.

\subsection{Trajectory Verification and Annotation}

We analyze the Pre-RL and RL200 reasoning trajectories of Mistral, Qwen2.5, and Qwen3 on the same 400 difficult validation questions. This targeted subset is used to examine execution failures rather than to estimate error frequencies over the full validation distribution.

We employ a GPT-6.1-sol agent via Codex CLI to inspect reasoning trajectories and identify the earliest adopted errors. Local computations are checked using executable operations from AlgeScope's task generator, while structural errors are assessed by examining operand selection, subproblem dependencies, intermediate-state updates, and result reintegration.
The verification does not require a predetermined reasoning path. Alternative operation orders and valid algebraic transformations are accepted when consistent with the task rules. In particular, a locally correct computation may still constitute a structural error if it uses an incorrect intermediate result or violates the dependencies of the original problem.

\subsection{First-Error Categories and Verified Execution Progress}

We classify trajectories according to the earliest adopted reasoning error or the terminal failure mode when no earlier error is identified. An error is considered adopted when its result is used in subsequent reasoning or incorporated into the final answer. Tentative errors that are explicitly discarded before use are not counted as adopted errors. Table~\ref{tab:taxonomy} summarizes the annotation categories.

\begin{table}[t]
\centering
\caption{First-error categories used in the trajectory analysis. M1 and M2 identify computation and structural errors, while M3 and M4 describe terminal failure modes.}
\label{tab:taxonomy}
\begingroup
\footnotesize
\setlength{\tabcolsep}{4pt}
\renewcommand{\arraystretch}{1.15}
\begin{tabularx}{\linewidth}{@{}lX@{}}
\toprule
Code & Annotation criterion \\
\midrule
M1 &
Local computation or rule-application error, including incorrect results from operations applied to the intended operands. \\
M2 &
Structural coordination error involving subproblem selection, dependencies, intermediate-state tracking, or result reintegration. \\
M3 &
Response truncation at the maximum token limit without a final answer and without an earlier identified adopted error. \\
M4 &
Incorrect answer without identifiable problem-solving progress or an earlier identified adopted error. \\
C &
Correct final answer without identified adopted process errors. \\
\bottomrule
\end{tabularx}
\endgroup
\end{table}

The distinction between M1 and M2 depends on whether the failure arises from local execution or structural coordination. For example, applying an operation incorrectly to the intended operands is classified as M1, whereas correctly applying an operation to operands from an incorrect subproblem is classified as M2. We define verified execution progress $F$ as the number of distinct original problem operations correctly executed and integrated before the first adopted error or response termination. This measure includes unary inversions and counts repeated execution of the same original operation only once. Computations that do not establish verified progress on the original problem are not credited.

\subsection{Paired Pre-RL and Post-RL Analysis}

We compare Pre-RL and RL200 trajectories for the same model and validation question. For each pair, we record the change in first-error category and verified execution progress $F$. The resulting error transition matrices (shown in Figure.~\ref{fig:execution-reliability}) characterize how failure patterns evolve during RL. For each transition type, we also examine the corresponding change in $F$ to distinguish limited execution progress from errors encountered after longer successful computation.

\input{figures/execution_reliability}

%% file: figures/execution_reliability.tex
\begin{figure*}[t]
\centering

\includegraphics[
    width=0.96\textwidth
]{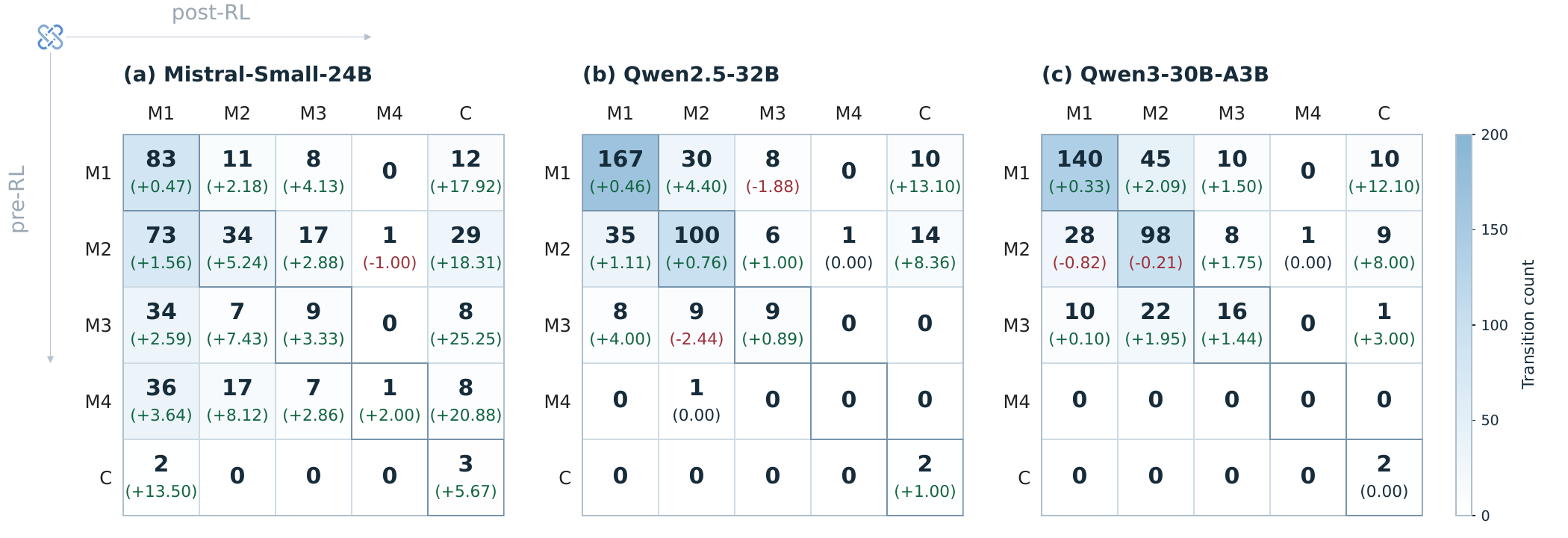}

\caption{
Comparisons of first-error category and verified execution progress $F$ before and after RL.
}

\label{fig:execution-reliability}
\end{figure*}

%% file: sections/appx_E.tex
\section{Coordination Ambiguity and RL Reinforcement}

\subsection{Additional Coordination Patterns Across Models}
\label{app:additional-models-coordination}

\begin{figure*}[t]
\centering
\includegraphics[
    width=0.9\textwidth
]{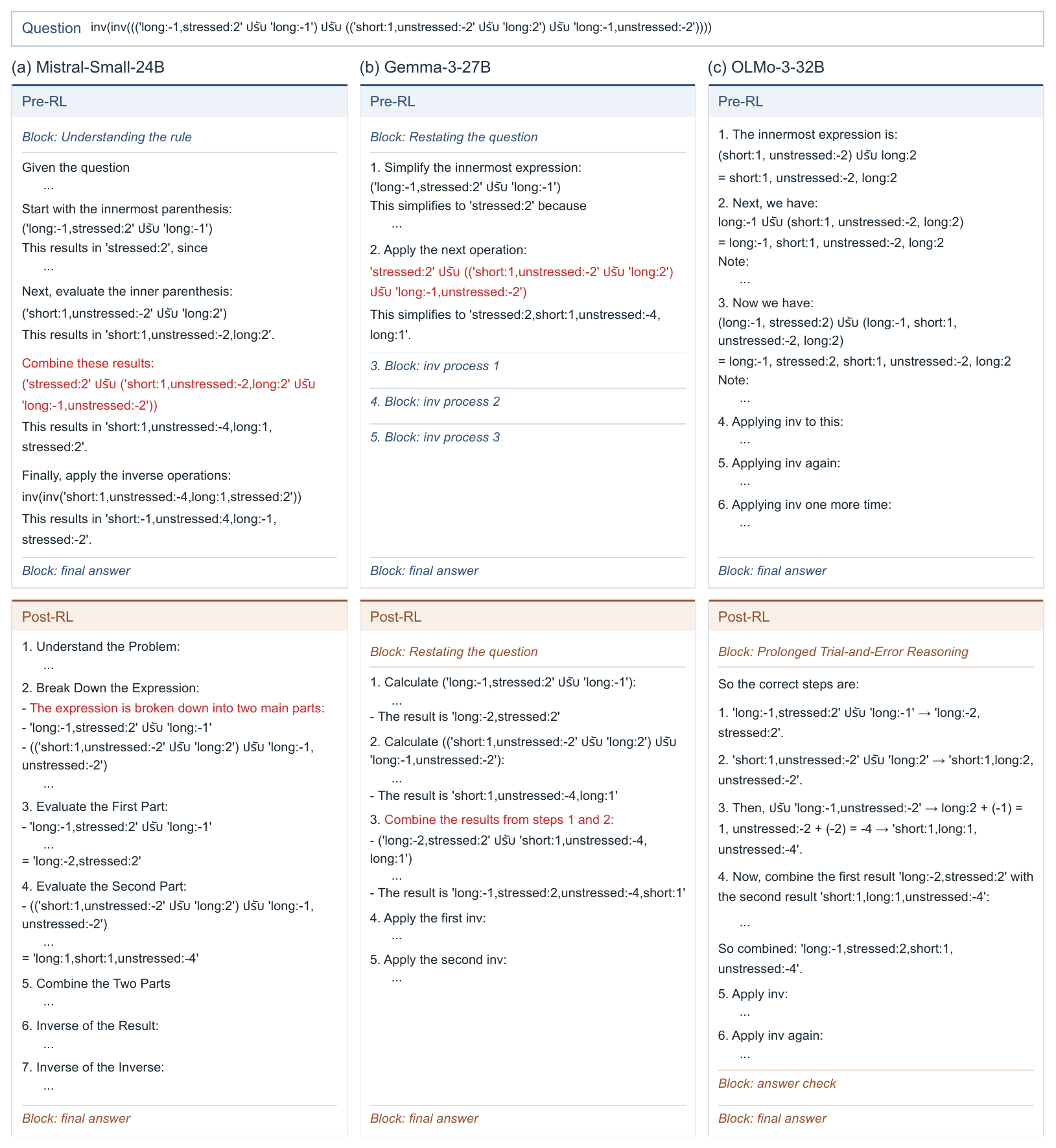}

\caption{
Comparisons of coordination patterns for Mistral, Gemma3 and Olmo3.
}
\label{fig:additional-coordination1}
\end{figure*}

\begin{figure*}[t]
\centering
\includegraphics[
    width=0.9\textwidth
]{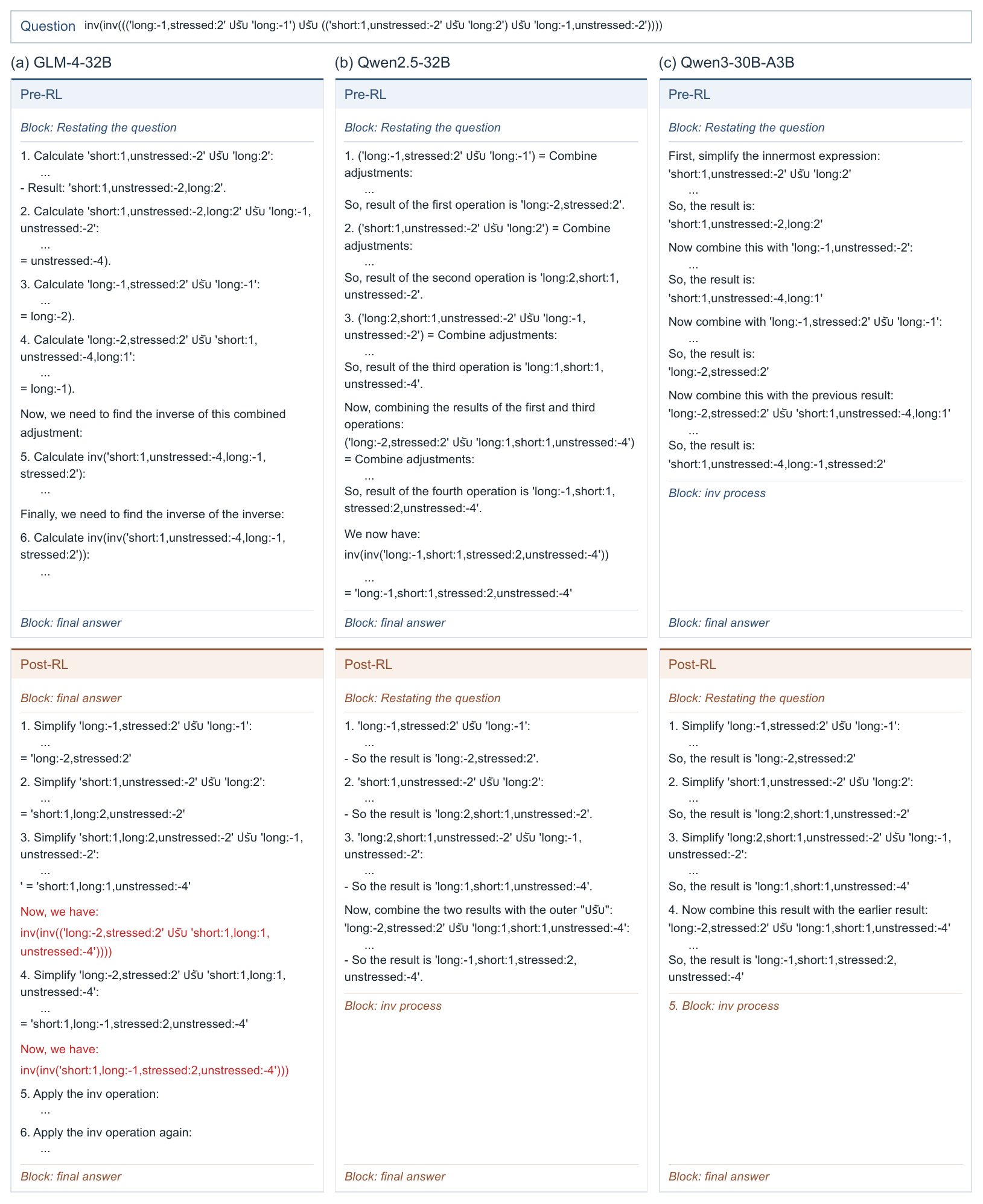}

\caption{
Comparisons of coordination patterns for Glm4, Qwen2.5 and Qwen3.
}
\label{fig:additional-coordination2}
\end{figure*}

Figure~\ref{fig:additional-coordination1} and Figure~\ref{fig:additional-coordination2} compare pre-RL and post-RL reasoning trajectories of six models on the same compositional algebra problem. We use \emph{coordination state} to describe the evolving organization of the reasoning process, including subproblem decomposition, intermediate results and their dependencies, and the remaining operations. An \emph{explicit coordination-state representation} makes this information visible through natural-language descriptions of problem decomposition, intermediate-result integration, and updates to the remaining expression. The red-highlighted passages illustrate selected instances of such representations.

Mistral and Gemma3 exhibit explicit coordination-state representations even before RL, despite errors in their local computations. Mistral explicitly combines intermediate results with unresolved subexpressions, while Gemma3 rewrites the remaining computation using previously obtained results. After RL, Mistral adopts a clearer decomposition into two main subproblems before execution, while Gemma3 explicitly combines the results of Steps 1 and 2. These examples illustrate that explicit structural coordination can coexist with incorrect local execution and can be further refined during RL.

OLMo3 and GLM4 exhibit different patterns of coordination-state maintenance. OLMo3's post-RL trajectory explicitly combines the results of earlier subcomputations after a prolonged reasoning process. GLM4's post-RL trajectory repeatedly updates the remaining expression using statements such as ``Now, we have ...'', explicitly incorporating intermediate results into the remaining problem structure.

In contrast, Qwen2.5 and Qwen3 predominantly proceed through successive local computations, with relatively limited explicit updates to the remaining problem structure. Although both models occasionally refer to earlier results, their displayed pre-RL and post-RL trajectories retain broadly similar reasoning organizations. These observations highlight the importance of not only referencing previous results but also maintaining clear structural relationships between subproblems throughout the reasoning process.

\subsection{Proof of Coordination-State Aliasing}
\label{app:coord-state-aliasing-proof}

\paragraph{Local dependency non-identifiability.}
Consider the two equally likely structural contexts $A$ and $B$ in Eq.~\ref{eq:dependency-aliasing-example}. They share identical local computation records $L_t$ for $S_1,\ldots,S_{t-1}$ but require different dependencies:
\[
D_t^{(A)}=k,\qquad D_t^{(B)}=s.
\]
Any policy relying only on $L_t$ must assign the same action probabilities in both contexts. Let $q=\pi(a_t=k\mid L_t)$. Its expected coordination accuracy is
\begin{equation}
J_{\mathrm{local}}
=\frac12q+\frac12(1-q)
=\frac12.
\end{equation}
Thus, local computation records alone cannot distinguish the required dependencies. Correct coordination requires additional structural information.

\paragraph{Proof of Proposition~\ref{prop:coord-state-aliasing}.}
Under the structural retrieval model in Eq.~\ref{eq:structural-retrieval}, let $\rho=\rho(\ell)$. The context-conditional observation distributions are
\begin{equation}
\begin{aligned}
P(O_t\mid A)&=(1-\rho)Q+\rho P_A^{\mathrm{ret}},\\
P(O_t\mid B)&=(1-\rho)Q+\rho P_B^{\mathrm{ret}}.
\end{aligned}
\end{equation}

Since the shared distribution $Q$ cancels, their total variation distance satisfies
\begin{equation}
\begin{aligned}
&\mathrm{TV}\bigl(P(O_t\mid A),P(O_t\mid B)\bigr)\\
&=\rho\,\mathrm{TV}
\bigl(P_A^{\mathrm{ret}},P_B^{\mathrm{ret}}\bigr)\\
&\leq\rho.
\end{aligned}
\end{equation}

The effective coordination state $Z_t=f(O_t)$ is obtained through the same representation mapping in both contexts. By the data-processing inequality for total variation distance,
\begin{equation}
{
\mathrm{TV}(P_A,P_B)
\leq
\mathrm{TV}\bigl(P(O_t\mid A),P(O_t\mid B)\bigr)
\leq\rho(\ell).
}
\end{equation}

Next, consider any coordination policy and define
\begin{equation}
h(z_t)=\pi(a_t=k\mid Z_t=z_t),
\qquad 0\leq h(z_t)\leq1.
\end{equation}

Since selecting $k$ is correct in context $A$ and selecting $s$ is correct in context $B$, the expected coordination accuracy is
\begin{equation}
\begin{aligned}
J_{\mathrm{coord}}
&=\frac12\mathbb E_{P_A}[h(Z_t)]\\
&\quad+\frac12\mathbb E_{P_B}[1-h(Z_t)]\\
&=\frac12+\frac12
\left(
\mathbb E_{P_A}[h(Z_t)]
-\mathbb E_{P_B}[h(Z_t)]
\right).
\end{aligned}
\end{equation}

By the variational characterization of total variation distance, for any $0\leq h\leq1$,
\begin{equation}
\mathbb E_{P_A}[h]
-\mathbb E_{P_B}[h]
\leq\mathrm{TV}(P_A,P_B).
\end{equation}

Combining the inequalities yields
\begin{equation}
{
J_{\mathrm{coord}}
\leq\frac{1+\rho(\ell)}2,
\qquad
P_{\mathrm{error}}
=1-J_{\mathrm{coord}}
\geq\frac{1-\rho(\ell)}2.
}
\end{equation}
This completes the proof.

\paragraph{Implication for RL gains.}
Suppose the effective state distributions $P_A$ and $P_B$ remain fixed during RL. The coordination accuracy bound then applies to any dependency-selection policy, including the post-RL policy $w_T$:
\begin{equation}
J_{\mathrm{coord}}(w_T)
\leq\frac{1+\rho(\ell)}2.
\end{equation}

Subtracting the initial accuracy gives
\begin{equation}
{
\Delta J_{\mathrm{RL}}
\leq
\frac{1+\rho(\ell)}2
-J_{\mathrm{coord}}(w_0).
}
\end{equation}

In particular, when $J_{\mathrm{coord}}(w_0)=1/2$,
\begin{equation}
\Delta J_{\mathrm{RL}}\leq\frac{\rho(\ell)}2.
\end{equation}

Under complete state aliasing, $P_A=P_B$, every policy based only on $Z_t$ has $J_{\mathrm{coord}}=1/2$. Therefore, optimizing the dependency-selection policy alone cannot improve the expected coordination accuracy without changing the underlying state distinguishability.

\subsection{Proof of Cross-Context Gradient Cancellation}
\label{app:grpo-aliasing-proof}

\paragraph{Expected group-relative policy gradient.}
Consider a fixed effective coordination state $z_t$ and structural context $c\in\{A,B\}$. Let $a_{t,1},\ldots,a_{t,G}$ be independent samples from $\pi_w(\cdot\mid z_t)$, with corresponding binary rewards $R_1,\ldots,R_G$.

Define
\begin{equation}
u_i=\nabla_w\log\pi_w(a_{t,i}\mid z_t),
\qquad
\bar R=\frac1G\sum_{j=1}^G R_j.
\end{equation}

The group-relative gradient estimator is
\begin{equation}
\hat g_c(z_t)
=\frac1G\sum_{i=1}^G(R_i-\bar R)u_i.
\end{equation}

By the score-function identity,
\begin{equation}
\mathbb E[u_i\mid z_t,c]=0,
\end{equation}
and
\begin{equation}
\mathbb E[R_i u_i\mid z_t,c]
=\nabla_w\mathbb E[R_i\mid z_t,c].
\end{equation}

Since different rollouts are independent,
\begin{equation}
\begin{aligned}
\mathbb E[\bar R u_i\mid z_t,c]
&=\frac1G\mathbb E[R_i u_i\mid z_t,c]\\
&\quad+\frac1G\sum_{j\neq i}
\mathbb E[R_j\mid z_t,c]
\mathbb E[u_i\mid z_t,c]\\
&=\frac1G\mathbb E[R_i u_i\mid z_t,c].
\end{aligned}
\end{equation}

Consequently,
\begin{equation}
\begin{aligned}
\mathbb E[\hat g_c(z_t)]
&=\frac1G\sum_{i=1}^G
\mathbb E[(R_i-\bar R)u_i\mid z_t,c]\\
&=\frac{G-1}{G}
\nabla_w\mathbb E[R\mid z_t,c].
\end{aligned}
\label{eq:group-gradient-identity-proof}
\end{equation}

Thus, under the stated assumptions, group-mean centering scales the expected single-decision policy gradient by $(G-1)/G$.

\paragraph{Proof of Proposition~\ref{prop:grpo-gradient-cancellation}.}
Recall the binary coordination policy
\begin{equation}
q_w(z_t)=\pi_w(a_t=k\mid Z_t=z_t).
\end{equation}

In context $A$, selecting $k$ is correct, whereas in context $B$, selecting $s$ is correct. Therefore,
\begin{equation}
\begin{aligned}
\mathbb E[R\mid z_t,A]&=q_w(z_t),\\
\mathbb E[R\mid z_t,B]&=1-q_w(z_t).
\end{aligned}
\end{equation}

Applying Eq.~\ref{eq:group-gradient-identity-proof}, we obtain
\begin{equation}
\begin{aligned}
\mathbb E[\hat g_A(z_t)]
&=\frac{G-1}{G}\nabla_w q_w(z_t),\\
\mathbb E[\hat g_B(z_t)]
&=-\frac{G-1}{G}\nabla_w q_w(z_t).
\end{aligned}
\end{equation}

Taking expectations over the effective coordination states gives
\begin{equation}
\begin{aligned}
\mathbb E[\hat g_A]
&=\frac{G-1}{G}
\mathbb E_{P_A}[\nabla_w q_w(Z_t)],\\
\mathbb E[\hat g_B]
&=-\frac{G-1}{G}
\mathbb E_{P_B}[\nabla_w q_w(Z_t)].
\end{aligned}
\end{equation}

Under complete state aliasing, $P_A=P_B$, so both contexts induce identical distributions of effective coordination states. Hence,
\begin{equation}
{
\mathbb E[\hat g_A]
=-\mathbb E[\hat g_B].
}
\end{equation}

Since contexts $A$ and $B$ occur with equal probability,
\begin{equation}
{
\mathbb E[\hat g]
=\frac12\mathbb E[\hat g_A]
+\frac12\mathbb E[\hat g_B]
=0.
}
\end{equation}
This proves the cross-context gradient cancellation result.

\paragraph{Nonzero within-group reinforcement signals.}
Complete state aliasing does not imply that individual rollout groups have zero advantages. For a fixed state $z_t$, let $q=q_w(z_t)$. A group contains both successful and unsuccessful dependency selections with probability
\begin{equation}
P(\mathrm{mixed\ reward}\mid z_t)
=1-q^G-(1-q)^G.
\end{equation}

For $G\geq2$ and $0<q<1$, this probability is strictly positive. Therefore, individual questions can provide nonzero group-relative advantages even when their expected gradients cancel across structural contexts.

\paragraph{Extension to partial state aliasing.}
We additionally consider partially distinguishable state distributions $P_A$ and $P_B$. Assume fixed features $\phi(z_t)$ satisfying
$\|\phi(z_t)\|\leq K$ and a logistic coordination policy
\begin{equation}
q_w(z_t)=\sigma(w^\top\phi(z_t)).
\end{equation}

The expected coordination accuracy is
\begin{equation}
J_{\mathrm{coord}}(w)
=\frac12\mathbb E_{P_A}[q_w(Z_t)]
+\frac12\mathbb E_{P_B}[1-q_w(Z_t)].
\end{equation}

Since the state distributions are fixed,
\begin{equation}
\nabla_wJ_{\mathrm{coord}}(w)
=\frac12
\left(
\mathbb E_{P_A}[\nabla_wq_w(Z_t)]
-\mathbb E_{P_B}[\nabla_wq_w(Z_t)]
\right).
\end{equation}

For the logistic policy,
\begin{equation}
\begin{aligned}
\nabla_wq_w(z_t)
&=q_w(z_t)(1-q_w(z_t))\phi(z_t),\\
\|\nabla_wq_w(z_t)\|
&\leq\frac K4.
\end{aligned}
\end{equation}

For any vector-valued function $f$ satisfying $\|f(z_t)\|\leq M$, the total variation inequality gives
\begin{equation}
\left\|
\mathbb E_{P_A}[f(Z_t)]
-\mathbb E_{P_B}[f(Z_t)]
\right\|
\leq2M\,\mathrm{TV}(P_A,P_B).
\end{equation}

Applying this inequality to $f(z_t)=\nabla_wq_w(z_t)$ yields
\begin{equation}
\begin{aligned}
\|\nabla_wJ_{\mathrm{coord}}(w)\|
&\leq\frac K4\mathrm{TV}(P_A,P_B)\\
&\leq\frac{K\rho(\ell)}4.
\end{aligned}
\end{equation}

Finally, applying the group-relative gradient identity in Eq.~\ref{eq:group-gradient-identity-proof},
\begin{equation}
{
\left\|\mathbb E[\hat g]\right\|
\leq
\frac{G-1}{G}\frac{K\rho(\ell)}4.
}
\label{eq:grpo-gradient-attenuation}
\end{equation}

This bound characterizes the magnitude of the expected coordination gradient under partial aliasing. It does not imply that nonzero gradients cannot improve the policy; the coordination accuracy ceiling provides the stronger limitation on achievable performance.

%% file: sections/appx_F.tex
\Needspace{12\baselineskip}
\section{Structural Intervention Protocols}
\label{app:ablations}

This appendix describes the two structural interventions examined in Section~\ref{sec:interventions}: oracle-routed execution and structured reasoning supervision. The former evaluates atomic execution under externally specified dependencies, while the latter examines whether explicit intermediate-state supervision improves autonomous compositional reasoning.

\subsection{Atomic and Oracle-Routed Evaluation}
\label{app:ablations:oracle}

We compare three evaluation settings to distinguish autonomous compositional reasoning from atomic execution under externally provided coordination. Reference execution routes are constructed from AlgeScope's algebraic rules and problem structure, specifying the required operations and their operands. In oracle-routed evaluation, the model executes individual operations following the reference route, with the required operands supplied externally. A question is considered correct only if all required operations are completed correctly. Atomic-all-steps evaluation instead measures accuracy across individual operations, independently of the outcomes of other steps.

These settings distinguish the ability to execute specified operations from the ability to autonomously coordinate them. However, oracle routing also changes the inference procedure and computation budget, so differences from end-to-end accuracy cannot be attributed exclusively to coordination ability.

\subsection{Ordinary and Structured SFT}
\label{app:ablations:structured}

We compare ordinary and structured reasoning supervision to examine the effect of explicit intermediate-state representations on compositional reasoning. The paired dataset contains 7,164 training questions with corresponding ordinary and structured reasoning trajectories. Ordinary supervision provides step-by-step computations, whereas structured supervision additionally makes intermediate-state updates and the remaining problem structure explicit. Both conditions use the same training questions and target answers.

\begin{wraptable}{r}{\SFTBandTableWidth}
\centering
\vspace{-8pt}
\caption{Validation accuracy (\%) across difficulty bands. Each entry reports Pre-RL $\rightarrow$ RL200.}
\label{tab:sft-bands}
\begingroup
\scriptsize
\setlength{\tabcolsep}{1.5pt}
\renewcommand{\arraystretch}{1.15}

\begin{tabular*}{\linewidth}{@{}l@{\extracolsep{\fill}}cc@{}}
\toprule
Difficulty & Ordinary & Structured \\
\midrule
\multicolumn{3}{@{}l}{\textit{Qwen2.5-32B}} \\
\midrule
ID 2--5    & 62.83$\to$63.35 & 65.58$\to$67.02 \\
OOD 6--9   & 33.91$\to$38.74 & 50.27$\to$53.08 \\
OOD 10--13 & 17.22$\to$20.43 & 39.79$\to$41.39 \\
OOD 14--17 & 11.88$\to$12.01 & 34.55$\to$36.03 \\
\addlinespace[3pt]
\midrule
\multicolumn{3}{@{}l}{\textit{Qwen3-30B-A3B}}\\
\midrule
ID 2--5    & 61.78$\to$63.48 & 63.35$\to$65.58 \\
OOD 6--9   & 30.56$\to$28.02 & 48.66$\to$48.39 \\
OOD 10--13 & 12.68$\to$10.68 & 34.18$\to$33.91 \\
OOD 14--17 &  7.02$\to$ 7.83 & 23.62$\to$25.10 \\
\bottomrule
\end{tabular*}
\endgroup
\vspace{-6pt}
\end{wraptable}

We conduct the intervention on Qwen2.5-32B and Qwen3-30B-A3B. For each model, both conditions are initialized from the same Base checkpoint and trained for 560 SFT updates. The resulting checkpoints are subsequently trained for 200 RL steps using outcome-based rewards.

This setup allows us to compare the performance obtained after SFT with the additional gains achieved during RL. Since ordinary and structured trajectories differ in their supervised content and token lengths, the comparison does not isolate the effect of any single formatting component.

Table~\ref{tab:sft-bands} provides additional results across difficulty bands. For Qwen2.5, structured supervision substantially improves performance on difficult OOD questions. At difficulties 14--17, Pre-RL accuracy increases from 11.88\% under ordinary supervision to 34.55\% under structured supervision. However, subsequent RL increases the structured model's accuracy only to 36.03\%, indicating limited additional improvement.

%% file: ref.bib
@article{dsr1,
   title={DeepSeek-R1 incentivizes reasoning in LLMs through reinforcement learning},
   volume={645},
   ISSN={1476-4687},
   url={http://dx.doi.org/10.1038/s41586-025-09422-z},
   DOI={10.1038/s41586-025-09422-z},
   number={8081},
   journal={Nature},
   publisher={Springer Science and Business Media LLC},
   author={Guo, Daya and Yang, Dejian and Zhang, Haowei and Song, Junxiao and Wang, Peiyi and Zhu, Qihao and Xu, Runxin and Zhang, Ruoyu and Ma, Shirong and Bi, Xiao and Zhang, Xiaokang and Yu, Xingkai and Wu, Yu and Wu, Z. F. and Gou, Zhibin and Shao, Zhihong and Li, Zhuoshu and Gao, Ziyi and Liu, Aixin and Xue, Bing and Wang, Bingxuan and Wu, Bochao and Feng, Bei and Lu, Chengda and Zhao, Chenggang and Deng, Chengqi and Ruan, Chong and Dai, Damai and Chen, Deli and Ji, Dongjie and Li, Erhang and Lin, Fangyun and Dai, Fucong and Luo, Fuli and Hao, Guangbo and Chen, Guanting and Li, Guowei and Zhang, H. and Xu, Hanwei and Ding, Honghui and Gao, Huazuo and Qu, Hui and Li, Hui and Guo, Jianzhong and Li, Jiashi and Chen, Jingchang and Yuan, Jingyang and Tu, Jinhao and Qiu, Junjie and Li, Junlong and Cai, J. L. and Ni, Jiaqi and Liang, Jian and Chen, Jin and Dong, Kai and Hu, Kai and You, Kaichao and Gao, Kaige and Guan, Kang and Huang, Kexin and Yu, Kuai and Wang, Lean and Zhang, Lecong and Zhao, Liang and Wang, Litong and Zhang, Liyue and Xu, Lei and Xia, Leyi and Zhang, Mingchuan and Zhang, Minghua and Tang, Minghui and Zhou, Mingxu and Li, Meng and Wang, Miaojun and Li, Mingming and Tian, Ning and Huang, Panpan and Zhang, Peng and Wang, Qiancheng and Chen, Qinyu and Du, Qiushi and Ge, Ruiqi and Zhang, Ruisong and Pan, Ruizhe and Wang, Runji and Chen, R. J. and Jin, R. L. and Chen, Ruyi and Lu, Shanghao and Zhou, Shangyan and Chen, Shanhuang and Ye, Shengfeng and Wang, Shiyu and Yu, Shuiping and Zhou, Shunfeng and Pan, Shuting and Li, S. S. and Zhou, Shuang and Wu, Shaoqing and Yun, Tao and Pei, Tian and Sun, Tianyu and Wang, T. and Zeng, Wangding and Liu, Wen and Liang, Wenfeng and Gao, Wenjun and Yu, Wenqin and Zhang, Wentao and Xiao, W. L. and An, Wei and Liu, Xiaodong and Wang, Xiaohan and Chen, Xiaokang and Nie, Xiaotao and Cheng, Xin and Liu, Xin and Xie, Xin and Liu, Xingchao and Yang, Xinyu and Li, Xinyuan and Su, Xuecheng and Lin, Xuheng and Li, X. Q. and Jin, Xiangyue and Shen, Xiaojin and Chen, Xiaosha and Sun, Xiaowen and Wang, Xiaoxiang and Song, Xinnan and Zhou, Xinyi and Wang, Xianzu and Shan, Xinxia and Li, Y. K. and Wang, Y. Q. and Wei, Y. X. and Zhang, Yang and Xu, Yanhong and Li, Yao and Zhao, Yao and Sun, Yaofeng and Wang, Yaohui and Yu, Yi and Zhang, Yichao and Shi, Yifan and Xiong, Yiliang and He, Ying and Piao, Yishi and Wang, Yisong and Tan, Yixuan and Ma, Yiyang and Liu, Yiyuan and Guo, Yongqiang and Ou, Yuan and Wang, Yuduan and Gong, Yue and Zou, Yuheng and He, Yujia and Xiong, Yunfan and Luo, Yuxiang and You, Yuxiang and Liu, Yuxuan and Zhou, Yuyang and Zhu, Y. X. and Huang, Yanping and Li, Yaohui and Zheng, Yi and Zhu, Yuchen and Ma, Yunxian and Tang, Ying and Zha, Yukun and Yan, Yuting and Ren, Z. Z. and Ren, Zehui and Sha, Zhangli and Fu, Zhe and Xu, Zhean and Xie, Zhenda and Zhang, Zhengyan and Hao, Zhewen and Ma, Zhicheng and Yan, Zhigang and Wu, Zhiyu and Gu, Zihui and Zhu, Zijia and Liu, Zijun and Li, Zilin and Xie, Ziwei and Song, Ziyang and Pan, Zizheng and Huang, Zhen and Xu, Zhipeng and Zhang, Zhongyu and Zhang, Zhen},
   year={2025},
   month=sep, pages={633–638} }

@misc{synlogic,
      title={SynLogic: Synthesizing Verifiable Reasoning Data at Scale for Learning Logical Reasoning and Beyond}, 
      author={Junteng Liu and Yuanxiang Fan and Zhuo Jiang and Han Ding and Yongyi Hu and Chi Zhang and Yiqi Shi and Shitong Weng and Aili Chen and Shiqi Chen and Yunan Huang and Mozhi Zhang and Pengyu Zhao and Junjie Yan and Junxian He},
      year={2025},
      eprint={2505.19641},
      archivePrefix={arXiv},
      primaryClass={cs.AI},
      url={https://arxiv.org/abs/2505.19641}, 
}

@misc{zeng2025simplerl,
      title={SimpleRL-Zoo: Investigating and Taming Zero Reinforcement Learning for Open Base Models in the Wild}, 
      author={Weihao Zeng and Yuzhen Huang and Qian Liu and Wei Liu and Keqing He and Zejun Ma and Junxian He},
      year={2025},
      eprint={2503.18892},
      archivePrefix={arXiv},
      primaryClass={cs.LG},
      url={https://arxiv.org/abs/2503.18892}, 
}

@misc{kang2026quagmires,
      title={Quagmires in SFT-RL Post-Training: When High SFT Scores Mislead and What to Use Instead}, 
      author={Feiyang Kang and Michael Kuchnik and Karthik Padthe and Marin Vlastelica and Ruoxi Jia and Carole-Jean Wu and Newsha Ardalani},
      year={2025},
      eprint={2510.01624},
      archivePrefix={arXiv},
      primaryClass={cs.LG},
      url={https://arxiv.org/abs/2510.01624}, 
}

@misc{dong2026rlstarts,
  title         = {{RL} Starts before {RL}: On Policy Distillation for Better Reinforcement Learning},
  author        = {Dong, Shuai and Zhu, Yongfu and Xu, Yuqi and Xie, Weichu and Liuwenpu and Wang, Ziyue and Tuo, Kaiwen and Wang, Congcong and Wang, Siyuan and Shao, Wenqi and Yang, Shuai and Zhao, Ji and Ma, Caoyuan and Chang, Wenzheng and Wu, Taiqiang and Yu, Xinlei and Wu, Hongrui and He, Xiaoxuan and Chen, Fangke and Wang, Dianyi and Tian, Kanghui and Chen, Sirry and Liu, Xingyu and Wu, Xiangnan and Guo, Jiawei and Hou, Haowen and Chen, LingHan and Wei, Zhongyu and Wang, Jiaqi},
  year          = {2026},
  eprint        = {2609.28145},
  archivePrefix = {arXiv},
  primaryClass  = {cs.LG},
  url           = {https://arxiv.org/abs/2609.28145}
}

@inproceedings{zhang2026interplay,
  title     = {On the Interplay of Pre-Training, Mid-Training, and {RL} on Reasoning Language Models},
  author    = {Zhang, Charlie and Neubig, Graham and Yue, Xiang},
  booktitle = {Proceedings of the 43rd International Conference on Machine Learning},
  series    = {Proceedings of Machine Learning Research},
  volume    = {306},
  pages     = {157861--157894},
  publisher = {PMLR},
  year      = {2026},
  url       = {https://proceedings.mlr.press/v306/zhang26en.html}
}

@misc{wang2026sharper,
  title         = {New Skills or Sharper Primitives? A Probabilistic Perspective on the Emergence of Reasoning in {RLVR}},
  author        = {Wang, Zhilin and Li, Yafu and Zhang, Shunkai and Wang, Zhi and Zhang, Haoran and Qu, Xiaoye and Cheng, Yu},
  year          = {2026},
  eprint        = {2602.08281},
  archivePrefix = {arXiv},
  primaryClass  = {cs.CL},
  url           = {https://arxiv.org/abs/2602.08281}
}

@inproceedings{kong2026modules,
  title     = {From Reasoning Traces to Reusable Modules: Understanding Compositional Generalization in Language Model Reasoning},
  author    = {Kong, Lingjing and Liu, Xin and Chen, Guangyi and Ma, Martin Q. and Song, Xiangchen and Sun, Yuekai and Yurochkin, Mikhail and Killian, Taylor W. and Salakhutdinov, Ruslan and Zhang, Kun and Xing, Eric P. and Liu, Zhengzhong},
  booktitle = {Proceedings of the 43rd International Conference on Machine Learning},
  series    = {Proceedings of Machine Learning Research},
  volume    = {306},
  pages     = {60023--60050},
  publisher = {PMLR},
  year      = {2026},
  url       = {https://proceedings.mlr.press/v306/kong26c.html}
}

@inproceedings{zheng2025processbench,
  title     = {{ProcessBench}: Identifying Process Errors in Mathematical Reasoning},
  author    = {Zheng, Chujie and Zhang, Zhenru and Zhang, Beichen and Lin, Runji and Lu, Keming and Yu, Bowen and Liu, Dayiheng and Zhou, Jingren and Lin, Junyang},
  booktitle = {Proceedings of the 63rd Annual Meeting of the Association for Computational Linguistics (Volume 1: Long Papers)},
  pages     = {1009--1024},
  address   = {Vienna, Austria},
  publisher = {Association for Computational Linguistics},
  year      = {2025},
  doi       = {10.18653/v1/2025.acl-long.50},
  url       = {https://aclanthology.org/2025.acl-long.50/}
}

@misc{wen2026implicit,
      title={Reinforcement Learning with Verifiable Rewards Implicitly Incentivizes Correct Reasoning in Base LLMs}, 
      author={Xumeng Wen and Zihan Liu and Shun Zheng and Shengyu Ye and Zhirong Wu and Yang Wang and Zhijian Xu and Xiao Liang and Junjie Li and Ziming Miao and Jiang Bian and Mao Yang},
      year={2025},
      eprint={2506.14245},
      archivePrefix={arXiv},
      primaryClass={cs.AI},
      url={https://arxiv.org/abs/2506.14245}, 
}

@misc{barzilai2026compositional,
      title={When Is Compositional Reasoning Learnable from Verifiable Rewards?}, 
      author={Daniel Barzilai and Yotam Wolf and Ronen Basri},
      year={2026},
      eprint={2602.07992},
      archivePrefix={arXiv},
      primaryClass={cs.LG},
      url={https://arxiv.org/abs/2602.07992}, 
}

@misc{chen2026reshaping,
      title={Reshaping Reasoning in LLMs: A Theoretical Analysis of RL Training Dynamics through Pattern Selection}, 
      author={Xingwu Chen and Tianle Li and Difan Zou},
      year={2025},
      eprint={2506.04695},
      archivePrefix={arXiv},
      primaryClass={cs.LG},
      url={https://arxiv.org/abs/2506.04695}, 
}

@misc{venhoff2026basemodels,
      title={Base Models Know How to Reason, Thinking Models Learn When}, 
      author={Constantin Venhoff and Iván Arcuschin and Philip Torr and Arthur Conmy and Neel Nanda},
      year={2026},
      eprint={2510.07364},
      archivePrefix={arXiv},
      primaryClass={cs.AI},
      url={https://arxiv.org/abs/2510.07364}, 
}

@misc{matsutani2026rlsqueezes,
      title={RL Squeezes, SFT Expands: A Comparative Study of Reasoning LLMs}, 
      author={Kohsei Matsutani and Shota Takashiro and Gouki Minegishi and Takeshi Kojima and Yusuke Iwasawa and Yutaka Matsuo},
      year={2026},
      eprint={2509.21128},
      archivePrefix={arXiv},
      primaryClass={cs.AI},
      url={https://arxiv.org/abs/2509.21128}, 
}

@misc{guo2025segment,
      title={Segment Policy Optimization: Effective Segment-Level Credit Assignment in RL for Large Language Models}, 
      author={Yiran Guo and Lijie Xu and Jie Liu and Dan Ye and Shuang Qiu},
      year={2025},
      eprint={2505.23564},
      archivePrefix={arXiv},
      primaryClass={cs.LG},
      url={https://arxiv.org/abs/2505.23564}, 
}

@misc{qu2026rlad,
      title={RLAD: Training LLMs to Discover Abstractions for Solving Reasoning Problems}, 
      author={Yuxiao Qu and Anikait Singh and Yoonho Lee and Amrith Setlur and Ruslan Salakhutdinov and Chelsea Finn and Aviral Kumar},
      year={2025},
      eprint={2510.02263},
      archivePrefix={arXiv},
      primaryClass={cs.AI},
      url={https://arxiv.org/abs/2510.02263}, 
}

@misc{huang2026tessy,
      title={How to Fine-Tune a Reasoning Model? A Teacher-Student Cooperation Framework to Synthesize Student-Consistent SFT Data}, 
      author={Zixian Huang and Kaichen Yang and Xu Huang and Feiyang Hao and Qiming Ge and Bowen Li and He Du and Kai Chen and Qipeng Guo},
      year={2026},
      eprint={2604.14164},
      archivePrefix={arXiv},
      primaryClass={cs.CL},
      url={https://arxiv.org/abs/2604.14164}, 
}

@misc{yang2026informative,
      title={Which Reasoning Trajectories Teach Students to Reason Better? A Simple Metric of Informative Alignment}, 
      author={Yuming Yang and Mingyoung Lai and Wanxu Zhao and Xiaoran Fan and Zhiheng Xi and Mingqi Wu and Chiyue Huang and Jun Zhao and Haijun Lv and Jian Tong and Yunhua Zhou and Yicheng Zou and Qipeng Guo and Tao Gui and Qi Zhang and Xuanjing Huang},
      year={2026},
      eprint={2601.14249},
      archivePrefix={arXiv},
      primaryClass={cs.CL},
      url={https://arxiv.org/abs/2601.14249}, 
}

@misc{yue2025reasoningcapacity,
      title={Does Reinforcement Learning Really Incentivize Reasoning Capacity in LLMs Beyond the Base Model?}, 
      author={Yang Yue and Zhiqi Chen and Rui Lu and Andrew Zhao and Zhaokai Wang and Yang Yue and Shiji Song and Gao Huang},
      year={2025},
      eprint={2504.13837},
      archivePrefix={arXiv},
      primaryClass={cs.AI},
      url={https://arxiv.org/abs/2504.13837}, 
}
